\documentclass[pdflatex,sn-mathphys-num]{sn-jnl}

\usepackage{graphicx}
\usepackage{multirow}
\usepackage{amsmath,amssymb,amsfonts}
\usepackage{amsthm}
\usepackage{mathrsfs}
\usepackage{xcolor}
\usepackage{textcomp}
\usepackage{manyfoot}
\usepackage{booktabs}
\usepackage{algorithm}
\usepackage{algorithmicx}
\usepackage{algpseudocode}
\usepackage{listings}
\usepackage{url}
\usepackage{rotating}
\usepackage{comment}
\usepackage{subfig}
\usepackage{threeparttable}

\usepackage{pdflscape}
\usepackage{caption}

\theoremstyle{thmstyleone}

\theoremstyle{thmstyletwo}

\theoremstyle{thmstylethree}

\newcommand{\blu}[1]{\textcolor{blue}{#1}}

\begin{document}

\title{Benchmarking Neural Architectures and Conditioning Strategies for Virtual Analog Modeling of Guitar Overdrive Pedals}

\author*[1]{\fnm{Francesco Ardan} \sur{Dal Rí}}\email{francesco.dalri-2@unitn.it}
\author[2]{\fnm{Oliviero} \sur{Massi}}\email{oliviero.massi@polimi.it}
\author[2]{\fnm{Riccardo} \sur{Giampiccolo}}\email{riccardo.giampiccolo@polimi.it}
\author[2]{\fnm{Alberto} \sur{Bernardini}}\email{alberto.bernardini@polimi.it}
\author[1]{\fnm{Nicola} \sur{Conci}}\email{nicola.conci@unitn.it}

\affil[1]{\orgdiv{Department of Information Engineering and Computer Science (DISI)}, \orgname{University of Trento}, \orgaddress{\street{Via Sommarive 9}, \city{Trento}, \postcode{38123}, \country{Italy}}}
\affil[2]{\orgdiv{Department of Electronics, Information and Bioengineering (DEIB)}, \orgname{Politecnico di Milano}, \orgaddress{\street{Piazza Leonardo Da Vinci 32}, \city{Milano}, \postcode{20133}, \country{Italy}}}

\abstract{Virtual Analog (VA) modeling aims to digitally reproduce the behavior of analog audio devices. Among these, an interesting use case is provided by guitar pedals, in particular overdrive pedals. They represent a particularly challenging application because of the strong nonlinear dynamics and user-adjustable controls that characterize them. While neural networks have demonstrated promising results for black-box VA modeling, the growing number of proposed architectures and conditioning strategies has made fair comparison increasingly difficult due to the lack of homogeneous datasets, experimental protocols, and evaluation metrics. This article presents a comprehensive benchmark of neural architectures and Feature-wise Linear Modulation (FiLM) conditioning mechanisms for the parametric modeling of guitar overdrive pedals using the Parametric OverDrive Dataset (\textit{pOD-set}), the largest publicly available dataset specifically designed for this task. We evaluate five representative neural architectures in combination with three conditioning methods over all devices in the dataset, for a total of 405 models trained and evaluated under a unified protocol, enabling a systematic comparison in terms of parametric modeling accuracy, parameter count, and estimated computational cost. Results show that time-varying FiLM improves convolutional models, achieving the best waveform-domain reconstruction when combined with a gated convolutional architecture, while a state-space model with standard FiLM yields the lowest spectral errors. The proposed benchmark establishes a reproducible reference for conditioned neural VA modeling and provides practical insights into the trade-offs between architectural design, conditioning strategy, reconstruction accuracy, and computational complexity, paving the way toward the development of increasingly effective neural VA models.}


\maketitle

\section{Introduction}
\label{intro}

Virtual Analog (VA) modeling aims to digitally reproduce the behavior of analog audio devices, typically effects and processors~\cite{valimaki2011virtual, pakarinen2011recent, bernardini2021wave}. In this domain, guitar pedals, especially overdrives, constitute a relevant field of investigation: from a technical viewpoint, they feature many nonlinearities, filtering and gain stages, resulting in a peculiar dynamic interaction with the input signal; from an application perspective, they likely constitute one of the most widespread types of effect, with many novel models being introduced yearly~\cite{light2021pedal}. Traditionally, Virtual Analog (VA) methods relied on circuit-level knowledge, adopting the so-called \textit{white-box} modeling approach. According to such paradigm, the digital model is derived from the circuit topology, component values, and physical models of nonlinear devices such as diodes, transistors, and vacuum tubes. Among these techniques, we find Wave Digital Filter models~\cite{yeh2008simulating, giampiccolo2022parallel, massi2024lipschitz}, state-space descriptions~\cite{yeh2009automated,holters2015generalized}, and port-Hamiltonian methods~\cite{falaize2013simulation}. These methods usually allow for high accuracy; however, they require schematic topology and electronic component values to be fully known, which in turn requires consolidated expertise in electronics, often implying reverse-engineering operations on more complex devices. \textit{Gray-box} methods, including block-oriented Hammerstein, Wiener, and Wiener--Hammerstein models, exploit partial knowledge of the processing structure by combining linear and nonlinear stages whose parameters are estimated from measured input-output data~\cite{giri2010block, novak2009nonlinear}. In contrast, \textit{black-box} methods, such as neural modeling~\cite{ramirez2019modeling,comunita2025differentiable,wright2019real}, allow us to learn the input-output transfer functions directly from paired dry/processed audio excerpts, making it suitable for devices whose internal details are either unavailable or difficult to model analytically. Deep learning-based approaches have already shown potential for real-time emulation of nonlinear circuits, including, for instance, guitar amplifiers~\cite{wright2020real}, compressors~\cite{simionato2023fully}, distortion pedals~\cite{eichas2016black}, or reverbs~\cite{papaleo2024evaluating}. 

A major challenge in VA modeling is parametric emulation. Audio devices typically expose several user-adjustable controls, usually implemented as potentiometers operated through knobs, allowing the behavior of the underlying analog circuit to be modified in real time~\cite{comunita2025differentiable, dalri2025morphdrive}. This is particularly relevant for black-box models, as varying the response of the circuit affects the behavior of the whole model. Overdrive circuits typically feature \textit{gain} (or drive) and \textit{tone} (or treble/filter) knobs that influence the degree of clipping and the spectral balance before or after the nonlinear stages. Depending on the circuit topology, these controls may also affect the operating point of the nonlinear stages. Therefore, processing models are required not only to reproduce a fixed device setting, but to jointly model the range of responses determined by the sampled user-adjustable controls. Many recent works on conditioned neural audio effects have addressed this issue by injecting control information into convolutional or recurrent networks through, e.g., direct concatenation~\cite{wright2019real, grotschla2026parametric, simionato2024conditioning}, feature-wise modulation~\cite{comunita2023modelling}, or hypernetwork-based mechanisms~\cite{yeh2024hyper}. Among these alternatives, Feature-wise Linear Modulation (FiLM)~\cite{perez2018film} is a common reference choice in the literature~\cite{simionato2024conditioning, comunita2023modelling, simionato2024hybrid, gu2025solid}, as it provides a compact and flexible conditioning interface that can be applied to different processing architectures without substantially changing their underlying structure.

Despite the fairly large number of proposed methods, conducting meaningful and fair comparisons across works remains difficult. Existing studies often rely on different modeling pipelines, experimental protocols, datasets, and evaluation metrics. Since VA models are typically able to converge with limited training data, datasets are often small, collected on different devices with inconsistent parameter configurations, hampering reproducibility and standardized evaluation across methods. More specifically, many works (see \cite{comunita2025differentiable, damskagg2019real, simionato2025comparative}) often apply individual pipelines to a selection of different devices; thus, comparisons under the same conditions and across perceptually similar devices are often overlooked.
In this context, the recently proposed Parametric OverDrive Dataset (\textit{pOD-set})~\cite{dalri2025morphdrive} provides a viable platform for performing benchmarks as it constitutes the largest publicly available dataset of guitar overdrive pedals. It comprises parametric recordings of $27$ diverse analog circuits, each measured over $36$ gain–tone control configurations, enabling systematic and reproducible comparison of modeling methods.

This paper thus aims to fill an existing research gap by presenting a systematic benchmark of neural architectures and FiLM-based conditioning mechanisms for analog overdrive emulation, performed on \textit{pOD-set}. In our benchmark, we compare five processing backbones, covering the main families currently used in neural audio effect modeling: Temporal Convolutional Networks (TCNs)~\cite{bai2018empirical, steinmetz2021efficient}, Gated Convolutional Networks (GCNs)~\cite{comunita2023modelling}, Long Short-Term Memory Networks (LSTMs)~\cite{wright2020real, martinez2020deep}, Gated Recurrent Units (GRUs)~\cite{wright2019real, wright2020real}, and S4-based State-Space Models~\cite{simionato2025comparative}. For each architecture, we evaluate three feature-wise conditioning variants: standard Feature-wise Linear Modulation (FiLM)~\cite{perez2018film, comunita2023modelling}, temporal FiLM (t-FiLM)~\cite{birnbaum2019temporal, comunita2023modelling}, and latent-code FiLM (z-FiLM)~\cite{lee2024conmod, dalri2025morphdrive}. The results show that no single architecture-conditioning pair is uniformly optimal across all criteria. While some configurations achieve slightly better error metrics, the preferred modeling strategy depends on the target metric, computational constraints, and intended usage, highlighting the need to consider accuracy, complexity, and estimated computational cost jointly.

The remainder of the article is organized as follows. Section~\ref{background} introduces relevant previous literature to better frame the problem; Section~\ref{sec:preliminaries} provides a comprehensive summary of the processing backbones and conditioning architectures evaluated in the benchmark; Section~\ref{sec:evaluation} describes the benchmark pipeline, training objectives, and motivates our hyperparameter choices; Section~\ref{sec:results} summarizes the results of our experiments; finally, the discussion and conclusions are presented in Sections~\ref{sec:discussion} and~\ref{sec:conclusion}, respectively. Appendix~\ref{app:per_pedal_results} includes detailed per-pedal and per-setting results. 

Finally, for further details, we refer the reader to the accompanying repository: \url{https://github.com/return-nihil/VA_pOD-set_benchmark}.

\section{Background}
\label{background}

As previously mentioned, black-box VA modeling approaches emulation as a system identification problem from paired dry and processed audio recordings. Instead of deriving a model from the circuit schematic, the model learns the input-output behavior directly from data. Earlier nonlinear system-identification approaches include, e.g., Volterra-series models~\cite{orcioni2018identification}, Wiener-series representations~\cite{schattschneider1999discrete}, and block-oriented structures such as Hammerstein, Wiener, and Wiener-Hammerstein models~\cite{novak2009nonlinear, giri2010block}; related approaches also allow for informed estimation of structural parameters, such as memory length and nonlinearity order~\cite{blanco2018method}, as well as exploration of candidate block-oriented topologies~\cite{schoukens2017identification}.
While these approaches remain pivotal for certain classes of nonlinear systems, their identification may involve structural ambiguities and practical challenges~\cite{schoukens2017identification}, especially when the target system exhibits strong dynamic behavior or parameter-dependent characteristics.

Deep Neural Networks (DNNs) have therefore become increasingly relevant for black-box VA modeling, as they can learn nonlinear device behavior directly from audio while remaining compatible with real-time inference, provided that the architecture is appropriately constrained~\cite{comunita2025differentiable, simionato2024hybrid, steinmetz2021efficient}. A large part of early neural black-box VA work focused on fixed-setting modeling, where the target device is reproduced under one operating condition, or a few discrete, independently modeled conditions. Examples include DNNs trained on different distortion circuits~\cite{damskagg2019real}, recurrent and WaveNet-style~\cite{van2016wavenet} models for tube amplifiers and distortion pedals~\cite{damskagg2019deep, wright2019real, wright2020real}, and more general end-to-end convolutional models for nonlinear audio effects and effect chains~\cite{ramirez2019modeling}. These works demonstrate the effectiveness of neural models for nonlinear audio processing, but they do not directly address the problem of continuously controlling a device across its entire user-adjustable parameter space.

\begin{table*}[t]
\centering
\scriptsize
\setlength{\tabcolsep}{2.5pt}
\renewcommand{\arraystretch}{1.15}
\begin{threeparttable}
\caption{Selected black-box VA modeling studies targeting overdrive devices. ``Arch.'' denotes the model architecture,  ``Cond.'' the conditioning mechanism, ``Settings'' the number of parameter configurations per device, ``Param.'' the number of trainable or fitted model parameters, and ``SR'' the sampling rate. ``Metrics'' lists the evaluation metrics. In the ``Cond.'' column, \textemdash{} indicates the absence of an explicit conditioning mechanism, while ``Interp.'' denotes interpolation between fixed-setting models. n.r. means not reported.}
\label{tab:background_methods}

\begin{tabular*}{\textwidth}{@{\extracolsep{\fill}}l c c c c c c@{}}
\toprule
\textbf{Work} &
\textbf{Arch.} &
\textbf{Cond.} &
\textbf{Settings} &
\textbf{Param.} &
\textbf{SR (kHz)} &
\textbf{Metrics} \\
\midrule

\begin{tabular}[t]{@{}c@{}}
Damsk\"agg\\ et al. \cite{damskagg2019real}
\end{tabular} &
WaveNet &
\textemdash{} &
$1$ &
n.r. &
$44.1$ &
ESR \\[0.25em]

Chowdhury \cite{chowdhury2020comparison} &
GRU &
Interp. &
$5$ &
$1,\!245$ &
$44.1$ &
ESR \\[0.25em]

\begin{tabular}[t]{@{}c@{}}
Simionato \&\\ Fasciani \cite{simionato2024conditioning}
\end{tabular} &
S4D &
FiLM-GCU\tnote{a} &
$9$ &
n.r. &
$48$ &
\begin{tabular}[t]{@{}c@{}}
MSE, ESR,\\ STFT
\end{tabular} \\[0.25em]

Yeh et al. \cite{yeh2024hyper} &
GRU &
Hyper &
$25$ &
$20,\!289$ &
$48$ &
$L^1$, STFT, LUFS \\[0.25em]

\begin{tabular}[t]{@{}c@{}}
Simionato \&\\ Fasciani \cite{simionato2025comparative}
\end{tabular} &
LSTM &
FiLM-GLU\tnote{b} &
$25$/$100$ &
$\sim800$ &
$48$ &
\begin{tabular}[t]{@{}c@{}}
MSE, ESR,\\ MNRMSE,\\ MSF, MSTFT
\end{tabular} \\[0.25em]

Dal R\'i et al. \cite{dalri2025morphdrive} &
GRU &
Hyper &
$36$ &
$20,\!769$ &
$48$ &
MSE, MR-STFT \\[0.25em]

\begin{tabular}[t]{@{}c@{}}
Esqueda \&\\ Murai \cite{esqueda2025antialiased}
\end{tabular} &
LRU\tnote{c} &
\textemdash{} &
$1$ &
$6,\!024$ &
$96$ &
ESR, Mel-STFT \\[0.25em]

Dal R\'i et al. \cite{dalri2026prism} &
TCN &
z-FiLM &
$36$ &
$334,\!677$ &
$48$ &
\begin{tabular}[t]{@{}c@{}}
STFT, ESR,\\ MSE, MAE
\end{tabular} \\

\bottomrule
\end{tabular*}

\begin{tablenotes}[flushleft]
\scriptsize
\item[] \textsuperscript{a} Gated Convolutional Unit;
        \textsuperscript{b} Gated Linear Unit;
        \textsuperscript{c} Linear Recurrent Unit.
\end{tablenotes}

\end{threeparttable}
\end{table*}

Parametric modeling, on the other hand, addresses this issue by explicitly conditioning the processing network on multiple device settings. 
Indeed, a practical parametric model should not approximate a single static mapping but a family of control-indexed mappings. Recent literature presents several examples of this approach. For instance, Schmitz and Embrechts extended LSTM-based tube-amplifier emulation to include the gain parameter~\cite{schmitz2018real}; Simionato \textit{et al.} analyzed several conditioning strategies for neural modeling, including direct control injection and feature-wise modulation~\cite{simionato2024conditioning}; Comunit{\`a} \textit{et al.} used GCNs along with t-FiLM for black-box audio effects~\cite{comunita2023modelling, comunita2025nablafx}. Hypernetwork-based conditioning has also been explored, where a separate network predicts part of the processing model from the control setting~\cite{yeh2024hyper, dalri2025morphdrive}. Other conditioning variants replace discrete raw control values with learned embeddings, as in latent-conditioning approaches for controllable modulation effects~\cite{lee2024conmod}, cross-setting overdrive modeling~\cite{dalri2025morphdrive}, or creative multi-band/multi-setting representations~\cite{dalri2026prism}.

While these works demonstrate substantial progress in the field, they rely on different data collections and evaluation protocols, making direct comparisons difficult to harmonize. For example, Wright \textit{et al.} sampled their target devices (a fuzz pedal and an amplifier) at five values of a single selected control, processing only guitar and bass material~\cite{wright2019real, mikkonen2024sampling}; Ram{\'i}rez and Reiss instead trained on the IDMT-SMT-Audio-Effects dataset~\cite{kehling2023idmt}, which contains isolated two-second notes and three settings for each effect~\cite{ramirez2019modeling}; Simionato \textit{et al.} compared conditioning strategies on software overdrive and compressor plugins with two controls sampled at three values each~\cite{simionato2024conditioning}. Additionally, Yeh \textit{et al.} recorded a denser 25-setting gain-tone grid, but for a single overdrive pedal~\cite{yeh2024hyper}, while Gr{\"o}tschla \textit{et al.} used active learning to automatically select informative amplifier settings rather than adopting a fixed recording grid~\cite{grotschla2026parametric}. Consequently, reported differences in evaluation metrics can be entangled with differences in devices, control sampling, input material, or specific deployment assumptions. 

Table~\ref{tab:background_methods} provides a selection of relevant papers that adopt black-box VA modeling methods specifically on analog overdrives. These works are heterogeneous not only in terms of architectures, but also in terms of data (i.e., number of per-device settings and sample rate, besides specific devices being modeled) and metrics reported, thus making direct comparison difficult. 
The recently introduced \textit{pOD-set} dataset~\cite{dalri2025morphdrive} is currently, to the best of our knowledge, the most extensive database of analog overdrive pedals, with $36$ gain-tone combinations processed through $27$ different devices, and enables a more direct comparison of processing architectures and FiLM-based conditioning mechanisms under a shared experimental protocol, thus motivating the focus of this work.

\section{Models and Conditioning}
\label{sec:preliminaries}

This section introduces the processing backbones and conditioning mechanisms considered in the benchmark. The goal is not to provide an exhaustive review of each architecture, but to establish a common notation and to summarize the model families later compared under the experimental protocol described in Section~\ref{sec:evaluation}.

All models explored in this benchmark address the same supervised learning task: given a dry audio segment $\mathbf{x} \in \mathbb{R}^{N}$ of length $N$ and a conditioning representation $\boldsymbol{\eta}$ associated with the target device setting, the model predicts the corresponding processed segment
\begin{equation}
    \hat{\mathbf{y}}=f_{\boldsymbol{\theta}}(\mathbf{x}; \boldsymbol{\eta})\,,
\end{equation}
where $\hat{\mathbf{y}}\in\mathbb{R}^N$ is the model output and $\boldsymbol{\theta}$ denotes the trainable parameters. The mapping $f_{\boldsymbol{\theta}}$ represents the full neural processing architecture, including any input/output projections, the stack of processing blocks, and the conditioning mechanisms. During training, the network parameters are optimized by minimizing a loss function $\mathcal{L}(\mathbf{y}, \hat{\mathbf{y}})$ computed between the estimated processed segment $\hat{\mathbf{y}}$ and the measured processed segment $\mathbf{y}\in\mathbb{R}^N$.
In this work, the conditioning vector $\boldsymbol{\eta}$ controls the processing model through one of the FiLM-based mechanisms described in Section~\ref{sec:conditioning}.

\subsection{Processing Backbones}
\label{subsec:backbones}

For all architectural descriptions below, we denote by
$\mathbf{h}^{(\ell-1)}[n]$ and $\mathbf{h}^{(\ell)}[n]$
the input and output hidden representations, respectively,
of layer or block $\ell$ at discrete-time sample $n$. The input representation is denoted by $\mathbf{h}^{(0)}$, and it is obtained from the dry signal, possibly through an initial projection. All backbones considered hereafter are causal, meaning that the output at sample $n$ depends only on input samples up to and including $n$.

\subsubsection{Temporal Convolutional Network (TCN)}

Temporal Convolutional Networks (TCNs) are a family of architectures closely related to the causal, dilated convolutional one originally popularized by WaveNet~\cite{van2016wavenet}, where exponentially increasing dilations allow the model to cover a large temporal receptive field while still preserving causality. Overall, dilated TCNs have become a standard choice for sequence modeling~\cite{bai2018empirical} and have been successfully applied to real-time neural audio-effect modeling~\cite{steinmetz2021efficient, dalri2026prism, comunita2025differentiable}. 

In the $\ell$th dilated convolutional block, the preactivation $\mathbf{a}^{(\ell)}[n]$ at sample $n$ is
\begin{equation}
    \mathbf{a}^{(\ell)}[n] = \sum_{k=0}^{K_\ell-1}\mathbf{W}^{(\ell)}[k] \,\mathbf{h}^{(\ell-1)}[{n-kd_\ell}] + \mathbf{b}^{(\ell)}\,,
\end{equation}
where $K_\ell$ is the kernel size, $d_\ell$ is the dilation factor, $\mathbf{W}^{(\ell)}[k]$ is the $k$th convolutional kernel tap, and $\mathbf{b}^{(\ell)}$ is a bias term. The block output is
\begin{equation}
    \mathbf{h}^{(\ell)}[n] = \phi\left(\mathbf{a}^{(\ell)}[n]\right) + \mathbf{R}^{(\ell)}\mathbf{h}^{(\ell-1)}[n]\,,
\end{equation}
where $\phi(\cdot)$ is a pointwise nonlinearity (i.e., $\tanh$) and $\mathbf{R}^{(\ell)}$ is a residual projection, possibly equal to the identity when the feature dimensions match. In this benchmark, the TCN follows this residual dilated-convolutional structure without the gated activation and skip-output structure of WaveNet \cite{van2016wavenet}.

For a stack of $L$ blocks, the receptive field is 
\begin{equation}
    \label{eq:rec-field}
    \mathcal{R} = 1 + \sum_{\ell=1}^{L}(K_\ell - 1)d_\ell\,.
\end{equation}
Thus, with exponentially increasing dilation factors, the temporal context grows exponentially with depth, while remaining explicit and allowing training to be parallelized over time.

\subsubsection{Gated Convolutional Network (GCN)}

Gated Convolutional Networks (GCNs) use the same causal dilated-convolutional structure as TCNs, but replace the simple pointwise activation with a WaveNet-style gated activation~\cite{van2016wavenet}.

In the $\ell$th block, two causal dilated convolutions are applied to the input hidden sequence. The filter branch is
\begin{equation}
    \mathbf{a}^{(\ell)}[n] = \sum_{k=0}^{K_\ell-1}\mathbf{W}^{(\ell)}_\mathrm{a}[k]\,\mathbf{h}^{(\ell-1)}[n-kd_\ell] + \mathbf{b}^{(\ell)}_\mathrm{a}\,,
\end{equation}
and the gate branch is
\begin{equation}
    \mathbf{q}^{(\ell)}[n] = \sum_{k=0}^{K_\ell-1}\mathbf{W}^{(\ell)}_\mathrm{q}[k]\, \mathbf{h}^{(\ell-1)}[n-kd_\ell] + \mathbf{b}^{(\ell)}_\mathrm{q}\,.
\end{equation}
Here, the subscripts ``$\mathrm{a}$" and ``$\mathrm{q}$" identify the filter and gate branches, respectively. Accordingly, $\mathbf{W}^{(\ell)}_\mathrm{a}[k]$ and $\mathbf{W}^{(\ell)}_\mathrm{q}[k]$ denote the $k$th taps of two independent convolutional kernels, with corresponding biases $\mathbf{b}^{(\ell)}_\mathrm{a}$ and $\mathbf{b}^{(\ell)}_\mathrm{q}$. The gated activation is 
\begin{equation}
    \mathbf{g}^{(\ell)}[n] = \tanh\!\left(\mathbf{a}^{(\ell)}[n]\right) \odot \sigma\!\left(\mathbf{q}^{(\ell)}[n]\right)\,,
\end{equation}
where $\sigma(\cdot)$ denotes the logistic sigmoid and $\odot$ denotes the element-wise multiplication (Hadamard product). The block output is computed as
\begin{equation}
    \mathbf{h}^{(\ell)}[n] = \mathbf{P}^{(\ell)}\mathbf{g}^{(\ell)}[n] + \mathbf{R}^{(\ell)}\mathbf{h}^{(\ell-1)}[n]\,.
\end{equation}

Here, $\mathbf{P}^{(\ell)}$ is a pointwise linear map and $\mathbf{R}^{(\ell)}$ is the residual projection. The multiplicative gate allows the sigmoid branch to modulate the filter branch activations in an input-dependent manner; causality is preserved by employing causal convolutions. In the implementation considered here, gated features from the convolutional blocks are also collected through skip connections before the final output projection.

\subsubsection{Long Short-Term Memory (LSTM)}

Long Short-Term Memory networks (LSTMs)~\cite{hochreiter1997long} represent a class of recurrent architectures with explicit state memory, historically constituting one of the most extensively applied models in black-box audio modeling~\cite{schmitz2018real,wright2019real,martinez2020deep}. Differently from convolutional models, which encode temporal context through a fixed receptive field, LSTMs update an internal state sample-by-sample through gated recurrence.

For the $\ell$th recurrent layer, let $\mathbf{c}^{(\ell)}[n]$ and $\mathbf{h}^{(\ell)}[n]$ denote the cell state and the hidden state at sample $n$, respectively. The standard LSTM update is defined by the input, forget, and output gates, whose trainable parameters are identified by the subscripts ``$\mathrm{i}$," ``$\mathrm{f}$," and ``$\mathrm{o}$," respectively:
\begin{equation}
    \begin{aligned}
    \mathbf{i}^{(\ell)}[n] = \sigma\!\left(\mathbf{W}_\mathrm{i}^{(\ell)}\mathbf{h}^{(\ell-1)}[n] + \mathbf{U}_\mathrm{i}^{(\ell)}\mathbf{h}^{(\ell)}[n-1] + \mathbf{b}_\mathrm{i}^{(\ell)}\right)\,,\\
    \mathbf{f}^{(\ell)}[n] = \sigma\!\left(\mathbf{W}_\mathrm{f}^{(\ell)}\mathbf{h}^{(\ell-1)}[n] + \mathbf{U}_\mathrm{f}^{(\ell)}\mathbf{h}^{(\ell)}[n-1] + \mathbf{b}_\mathrm{f}^{(\ell)}\right)\,,\\
    \mathbf{o}^{(\ell)}[n] = \sigma\!\left(\mathbf{W}_\mathrm{o}^{(\ell)}\mathbf{h}^{(\ell-1)}[n] + \mathbf{U}_\mathrm{o}^{(\ell)}\mathbf{h}^{(\ell)}[n-1] + \mathbf{b}_\mathrm{o}^{(\ell)}\right)\,,
    \end{aligned}
\end{equation}
and by the candidate cell update
\begin{equation}
    \tilde{\mathbf{c}}^{(\ell)}[n] = \tanh\!\left(\mathbf{W}_\mathrm{c}^{(\ell)}\mathbf{h}^{(\ell-1)}[n] + \mathbf{U}_\mathrm{c}^{(\ell)}\mathbf{h}^{(\ell)}[n-1] + \mathbf{b}_\mathrm{c}^{(\ell)}\right)\,.
\end{equation}
The cell and hidden states are then updated as 
\begin{equation}
    \begin{aligned}
    \mathbf{c}^{(\ell)}[n] &= \mathbf{f}^{(\ell)}[n] \odot \mathbf{c}^{(\ell)}[n-1] + \mathbf{i}^{(\ell)}[n] \odot \tilde{\mathbf{c}}^{(\ell)}[n]\,,\\
    \mathbf{h}^{(\ell)}[n] &= \mathbf{o}^{(\ell)}[n] \odot \tanh\!\left(\mathbf{c}^{(\ell)}[n]\right)\,.
    \end{aligned}
\end{equation}
The matrices $\mathbf{W}^{(\ell)}_\imath$ act on the current layer input,  $\mathbf{U}^{(\ell)}_\imath$ act on the previous hidden state, and  $\mathbf{b}^{(\ell)}_\imath$ are bias terms, with $\imath \in \{\mathrm{i},\mathrm{f}, \mathrm{o}, \mathrm{c}\}$ identifying the corresponding gate or candidate update.

In this benchmark, we use a standard unidirectional LSTM and reset its recurrent states at the beginning of each independently processed sequence during training, following the same segment-based protocol used for the other backbones. In streaming deployment, the same model could instead carry its states across successive blocks, making the LSTM a useful comparison point for assessing the role of explicit state propagation in overdrive modeling.

\subsubsection{Gated Recurrent Unit (GRU)}

Gated Recurrent Units (GRUs) provide a second recurrent baseline with a simpler gating structure than LSTMs~\cite{chung2014empirical}. They have also been widely applied to black-box modeling of amplifiers, distortion circuits, and audio effects~\cite{yeh2024hyper, wright2019real, simionato2025comparative}. Unlike LSTMs, GRUs do not maintain a separate cell state, and temporal information is carried directly by the hidden state through reset and update gates. 

For the $\ell$th recurrent layer, the reset gate $\mathbf{r}^{(\ell)}[n]$ and update gate $\mathbf{u}^{(\ell)}[n]$ are computed using parameter sets identified by the subscripts $\mathrm{r}$ and $\mathrm{u}$, respectively:
\begin{equation}
    \begin{aligned}
    \mathbf{r}^{(\ell)}[n] = \sigma\!\left(\mathbf{W}_\mathrm{r}^{(\ell)}\mathbf{h}^{(\ell-1)}[n] + \mathbf{U}_\mathrm{r}^{(\ell)}\mathbf{h}^{(\ell)}[n-1] + \mathbf{b}_\mathrm{r}^{(\ell)}\right)\,,\\
    \mathbf{u}^{(\ell)}[n] = \sigma\!\left(\mathbf{W}_\mathrm{u}^{(\ell)}\mathbf{h}^{(\ell-1)}[n] + \mathbf{U}_\mathrm{u}^{(\ell)}\mathbf{h}^{(\ell)}[n-1] + \mathbf{b}_\mathrm{u}^{(\ell)}\right)\,.
    \end{aligned}
\end{equation}
Using the same convention, the subscript ``$\mathrm{h}$" denotes the parameter set associated with the candidate hidden state 
\begin{equation}
    \tilde{\mathbf{h}}^{(\ell)}[n] = \tanh\!\left(\mathbf{W}_\mathrm{h}^{(\ell)}\mathbf{h}^{(\ell-1)}[n] + \mathbf{U}_\mathrm{h}^{(\ell)}\left(\mathbf{r}^{(\ell)}[n]\odot\mathbf{h}^{(\ell)}[n-1]\right) + \mathbf{b}_\mathrm{h}^{(\ell)}\right)\,.
\end{equation}
The hidden state is then updated as
\begin{equation}
    \mathbf{h}^{(\ell)}[n] = \left(1- \mathbf{u}^{(\ell)}[n]\right) \odot \mathbf{h}^{(\ell)}[n-1] + \mathbf{u}^{(\ell)}[n] \odot \tilde{\mathbf{h}}^{(\ell)}[n]\,.
\end{equation}

The reset gate controls how much of the previous hidden state contributes to the candidate update, while the update gate controls the interpolation between the previous hidden state and the candidate state. As for the LSTM, we use a standard unidirectional GRU and reset the recurrent state at the beginning of each independently processed sequence.

\subsubsection{Diagonal State-Space Model (S4D)}

S4D~\cite{gu2022parameterization} belongs to the family of structured state-space sequence models~\cite{gu2022train}, which have been recently investigated for VA applications~\cite{simionato2025comparative, yin2024modeling, comunita2025differentiable}. These models introduce a latent state whose temporal evolution is driven by the input signal. In continuous time $t$, a Single-Input Single-Output (SISO) state-space system with real-valued input and output signals and an $H$-dimensional complex-valued latent state can be written as
\begin{equation}
    \frac{d\mathbf{s}(t)}{dt}= \mathbf{A}\mathbf{s}(t)+\mathbf{B}u(t),
    \qquad
    \blu{y(t)=2\Re\!\left\{\mathbf{C}\mathbf{s}(t)\right\}+Du(t)\,,}
\end{equation}
where $\mathbf{s}(t) \in \mathbb{C}^{H}$ is the latent state, $u(t)$, $y(t) \in \mathbb{R}$ are the input and output signals, and $\mathbf{A} \in \mathbb{C}^{H \times H}$, $\mathbf{B} \in \mathbb{C}^{H \times 1}$, $\mathbf{C} \in \mathbb{C}^{1 \times H}$, and $D \in \mathbb{R}$ parameterize the system. Since the non-real modes of a real-valued system occur in conjugate pairs, the factor $2\Re\{\cdot\}$ accounts for both contributions while explicitly retaining only one mode from each pair, thereby ensuring a real-valued output.
 
After discretization, the same system can be evaluated either recurrently or as an equivalent causal convolution, where the kernel is determined by the discretized state-space parameters. S4D simplifies the original S4 formulation by using a diagonal state matrix, allowing this kernel to be computed efficiently while retaining the interpretation of the layer as a learned long-context convolution~\cite{gu2022parameterization}.

In this work, we use a lightweight S4D backbone that preserves the diagonal state-space convolution but keeps the surrounding neural block minimal. The S4D operator is applied channel-wise, and mixing is provided by the surrounding pointwise linear layers. Denoting by $\mathbf{h}^{(\ell)}$ the hidden sequence at block $\ell$, each processing block is summarized as
\begin{equation}
    \begin{aligned}
        \mathbf{v}^{(\ell)}[n]
    &=
    \phi\!\left(
        \mathbf{W}^{(\ell)}\mathbf{h}^{(\ell-1)}[n] + \mathbf{b}^{(\ell)}
    \right)\,, \\
    \tilde{\mathbf{v}}^{(\ell)}[n]
    &=
    \operatorname{S4D}^{(\ell)}\!\left(\mathbf{v}^{(\ell)}\right)[n]\,, \\
    \mathbf{h}^{(\ell)}[n]
    &=
    \phi\!\left(\tilde{\mathbf{v}}^{(\ell)}[n]\right)
    +
    \mathbf{d}^{(\ell)} \odot \mathbf{h}^{(\ell-1)}[n]\,.
    \end{aligned}
\end{equation}
Here, $\operatorname{S4D}^{(\ell)}(\cdot)$ denotes the channel-wise causal convolution operator induced by the diagonal state-space model, and $\phi(\cdot)$ is a pointwise nonlinearity (i.e., $\tanh$). The matrix $\mathbf{W}^{(\ell)}$ and bias $\mathbf{b}^{(\ell)}$ define the pointwise input projection, while $\mathbf{d}^{(\ell)}$ denotes a learned per-channel residual scaling, implemented as a depthwise $1\times1$ convolution and represented by the Hadamard product. This provides an efficient state-space baseline under the same training and profiling framework used for the other backbones.

\subsection{Conditioning Mechanisms}
\label{sec:conditioning}

The following subsection describes the conditioning mechanisms used to control the processing backbones. In all cases, the conditioning information is associated with the target device setting. We denote this conditioning representation by $\boldsymbol{\eta}$, which may contain the normalized gain and tone values or, depending on the conditioning mechanism, a learned embedding. Although direct concatenation of control parameters in the audio features space has been previously adopted in neural VA modeling \cite{wright2019real, yeh2024hyper}, we decided to focus on feature-wise modulation \cite{perez2018film} conditioning because it provides a common modulation mechanism across different architectural families; moreover, previous studies demonstrated improved reconstruction accuracy over concatenation \cite{simionato2024conditioning, yeh2024hyper}. All three conditioning mechanisms adopted in this study are based on the same principle: a lightweight conditioning network maps the setting representation to scale and shift coefficients, $\boldsymbol{\gamma}$ and $\boldsymbol{\beta}$, which are then used to modulate intermediate activations of the audio-processing backbone. Thus, the three variants described here differ in how these coefficients are generated.

\subsubsection{Feature-wise Linear Modulation (FiLM)}

Feature-wise Linear Modulation (FiLM)~\cite{perez2018film} applies an affine transformation to intermediate feature maps, with scale and shift parameters predicted from a conditioning representation. Given an intermediate activation $\mathbf{h}$, FiLM is defined as
\begin{equation}
    \mathrm{FiLM}(\mathbf{h}\mid\boldsymbol{\eta})
    =
    \boldsymbol{\gamma}(\boldsymbol{\eta})\odot\mathrm{BN}(\mathbf{h})
    +
    \boldsymbol{\beta}(\boldsymbol{\eta})\,,
\end{equation}
where $\mathrm{BN}(\cdot)$ is batch normalization, $\boldsymbol{\gamma}(\boldsymbol{\eta})$ and $\boldsymbol{\beta}(\boldsymbol{\eta})$ are conditioning-dependent channel-wise scale and shift parameters, while $\odot$ denotes the Hadamard product. In this benchmark, $\boldsymbol{\eta}$ is a two-dimensional vector containing the normalized gain and tone values of the target setting.

Since $\boldsymbol{\gamma}(\boldsymbol{\eta})$ and $\boldsymbol{\beta}(\boldsymbol{\eta})$ depend only on the target setting, the modulation coefficients are constant over time for a given input segment. Therefore, FiLM provides a simple conditioning mechanism that does not introduce additional streaming latency.

\subsubsection{Temporal FiLM (t-FiLM)}

Temporal FiLM (t-FiLM)~\cite{birnbaum2019temporal} extends FiLM by allowing the affine modulation parameters to vary over time. Rather than predicting a single pair of scale and shift parameters for the whole sequence, t-FiLM divides the feature map into temporal blocks, and predicts block-dependent modulation parameters.

In our implementation, the normalized activations are divided into non-overlapping blocks of $128$ samples. Each block $m$ is summarized by a vector $\boldsymbol{\rho}_m\in \mathbb{R}^{C_\rho}$, obtained through channel-wise temporal max-pooling, where $C_\rho$ is the number of feature channels. The conditioning vector $\boldsymbol{\eta}$ is mapped to an embedding $\mathbf{e}(\boldsymbol{\eta})$ through a trainable three-layer MLP with LeakyReLU activations, jointly optimized with the processing backbone. A lightweight LSTM controller $g_{\boldsymbol{\psi}}$, with trainable parameters $\boldsymbol{\psi}$, then predicts
\begin{equation}
    (\boldsymbol{\gamma}_{m},\boldsymbol{\beta}_{m})
    =
    g_{\boldsymbol{\psi}}
    \left(\boldsymbol{\rho}_{m-1},
    \mathbf{e}(\boldsymbol{\eta})\right)\,,
\end{equation}
where $\boldsymbol{\gamma}_{m},\boldsymbol{\beta}_{m}$ are the channel-wise scale and shift coefficients applied throughout block $m$. The controller propagates its recurrent state across successive blocks, while the preceding-block summary is initialized as $\boldsymbol{\rho}_{-1}=\mathbf{0}$. By using the preceding rather than the current block summary, the modulation parameters depend only on past activations and the target device setting, preserving causality.

Time-varying modulation has been used for black-box modeling of audio effects whose behavior cannot be fully captured by static feature modulation~\cite{comunita2023modelling, gu2025solid}. In our experiments, the t-FiLM controller is kept lightweight to prevent the conditioning module from dominating the processing backbone and to reflect the short-memory nature of the overdrive modeling task.

\subsubsection{Latent-Code FiLM (z-FiLM)}

Latent-code FiLM (z-FiLM) is a FiLM variant in which the modulation parameters are predicted from a learned latent code \blu{$\mathbf{z}\in \mathbb{R}^{C_z}$} rather than directly from the gain-tone vector:
\begin{equation}
    \mathrm{z\text{-}FiLM}(\mathbf{h}\mid\mathbf{z})
    =
    \boldsymbol{\gamma}(\mathbf{z})\odot\mathrm{BN}(\mathbf{h})
    +
    \boldsymbol{\beta}(\mathbf{z})\,.
\end{equation}
Unlike t-FiLM, whose conditioning embedding is obtained directly from the gain-tone controls through a jointly trained MLP, z-FiLM employs latent representations extracted from a separately trained Variational AutoEncoder (VAE)~\cite{kingma2014autoencoding}. It is motivated by embedding-based conditioning strategies for controllable audio effects and cross-setting modeling, where learned representations are used to encode aspects of the target response that may not be fully captured by the explicit control values~\cite{lee2024conmod, dalri2025morphdrive, dalri2026prism}. For instance, depending on the device that is being modeled, nearby gain-tone settings may still produce perceptually or dynamically different responses, while the ones farther apart may still exhibit similar behavior.

In this benchmark, latent codes are extracted from the per-setting sinusoidal sweep recordings provided in \textit{pOD-set}~\cite{dalri2025morphdrive}. For each pedal, a VAE is trained on the available sweep profiles. Given the processed sweep response, represented as a vector $\mathbf{y}_\mathrm{sw}$, the encoder defines an approximate posterior
\begin{equation}
    q(\mathbf{z}\mid \mathbf{y}_\mathrm{sw}) = \mathcal{N}(\boldsymbol{\mu}(\mathbf{y}_\mathrm{sw}), \operatorname{diag}(\boldsymbol{\sigma}^2(\mathbf{y}_\mathrm{sw})))\,,
\end{equation}
where $\mathcal{N}(\cdot, \cdot)$ denotes a multivariate Gaussian distribution, and $\boldsymbol{\mu}(\mathbf{y}_\mathrm{sw})$ and $\boldsymbol{\sigma}^2(\mathbf{y}_\mathrm{sw})$ are the mean and diagonal variance predicted by the encoder. A latent sample $\mathbf{z} \sim q(\mathbf{z} \mid\mathbf{y}_\mathrm{sw})$ is then passed to the decoder, which reconstructs the sweep response as $\hat{\mathbf{y}}_\mathrm{sw}$. The VAE is trained by minimizing
\begin{equation}
    \mathcal{L}_{\mathrm{VAE}}
    =
    \lambda_{\mathrm{rec}}\lVert \hat{\mathbf{y}}_\mathrm{sw}-\mathbf{y}_\mathrm{sw}\rVert_1
    +
    \lambda_{\mathrm{KL}}
    D_{\mathrm{KL}}\!\left(q(\mathbf{z}\mid \mathbf{y}_\mathrm{sw})\,\|\,p(\mathbf{z})\right)\,,
\end{equation}
where $D_\mathrm{KL}$ is the Kullback--Leibler divergence, $p(\mathbf{z}) = \mathcal{N}(\mathbf{0}, \mathbf{I})$ is the standard multivariate Gaussian prior over the latent variable $\mathbf{z}$, and $\lambda_\mathrm{rec}$ and $\lambda_\mathrm{KL}$ weight the reconstruction and regularization terms. After training, the encoder means $\boldsymbol{\mu}(\mathbf{y}_\mathrm{sw})$ are stored and used as deterministic per-setting embeddings for z-FiLM conditioning.

\subsection{Neural Architectures}
\begin{figure*}[t]
    \centering
    \includegraphics[width=0.99\linewidth]{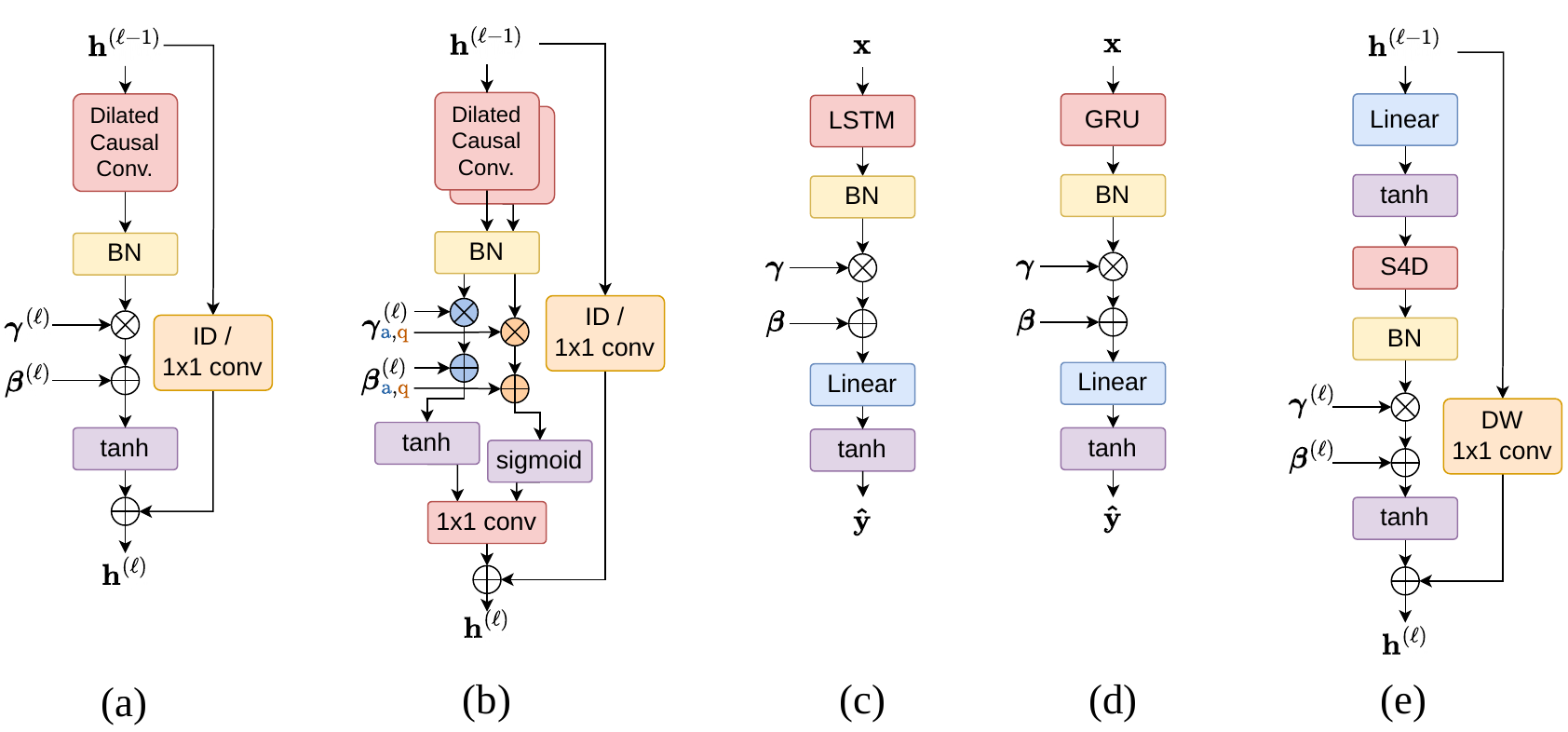}
    \vspace{0.3cm}
    \caption{Injection points of the conditioning coefficients in the considered neural architectures. Panels (a), (b), and (e) show conditioned TCN, GCN, and S4D blocks, respectively, where $\mathbf{h}^{(\ell-1)}$ and $\mathbf{h}^{(\ell)}$ denote block input and output feature sequences.} Panels (c) and (d) show the full LSTM and GRU networks, where conditioning is applied once after the recurrent stack. The FiLM-based modulation scale and shift coefficients are labeled according to their corresponding block or branch. BN: batch normalization; ID: identity or residual connection; DW: depth-wise convolution.
    \label{fig:injection}
\end{figure*}

The complete models considered in this benchmark are obtained by combining the processing backbones described in Section~\ref{subsec:backbones} with one of the FiLM-based conditioning mechanisms introduced in Section~\ref{sec:conditioning}. 
Internally, the different backbones are conditioned at different points of the architecture, as summarized in Figure~\ref{fig:injection}. 

For the TCN, GCN, and S4D backbones, conditioning is applied block-wise. In Figure~\ref{fig:injection}a, b, and e, $\mathbf{h}^{(\ell-1)}$ and $\mathbf{h}^{(\ell)}$ denote the complete hidden feature sequences at the input and output of block $\ell$, respectively. Each conditioned block has a dedicated conditioning generator, which maps the conditioning representation to channel-wise FiLM scale and shift coefficients. For the TCN and S4D blocks, these coefficients are denoted by $\boldsymbol{\gamma}^{(\ell)}$ and $\boldsymbol{\beta}^{(\ell)}$. For the GCN block, separate coefficients are generated for the filter and gate branches, denoted by $\boldsymbol{\gamma}^{(\ell)}_{\mathrm{a}}, \boldsymbol{\beta}^{(\ell)}_{\mathrm{a}}$ and $\boldsymbol{\gamma}^{(\ell)}_{\mathrm{q}}, \boldsymbol{\beta}^{(\ell)}_{\mathrm{q}}$, respectively.

As shown in Figure~\ref{fig:injection}a, FiLM modulation is applied in the TCN block to the output of the causal dilated convolution, before the pointwise nonlinearity and residual addition. For the GCN block, shown in Figure~\ref{fig:injection}b, the same operation is applied independently to the filter and gate branches before the gated activation. Therefore, each GCN block uses two pairs of conditioning coefficients. Finally, in the S4D block shown in Figure~\ref{fig:injection}e, FiLM modulation is applied after the diagonal state-space operator and before the final nonlinearity and residual addition.

For the recurrent backbones, conditioning is instead applied after the recurrent stack. The LSTM and GRU process the complete input sequence and produce a hidden sequence, which is then normalized and modulated by a single FiLM stage before the final output projection, as shown in Figure~\ref{fig:injection}c and Figure~\ref{fig:injection}d. Since this conditioning stage is unique in the recurrent models, its coefficients are denoted simply by $\boldsymbol{\gamma}$ and $\boldsymbol{\beta}$. Thus, unlike the TCN, GCN, and S4D models, the recurrent models are not conditioned through repeated processing blocks.

In the configuration used in this benchmark, the TCN and GCN models contain ten conditioned processing blocks, while the S4D model contains four. The LSTM and GRU models use a single recurrent layer, and therefore a single conditioning stage after that layer. Static FiLM and z-FiLM produce conditioning coefficients that are constant over the input segment for a given target setting, whereas t-FiLM allows them to vary across temporal blocks while preserving the same injection points. 

\section{Evaluation Pipeline}
\label{sec:evaluation}

We benchmark $27$ analog overdrive pedals with five processing backbones and three FiLM-based conditioning mechanisms for parametric emulation. Each backbone is trained independently for each pedal and conditioning strategy, resulting in a total of $405$ individual models. The goal of our work is not to identify a universally optimal architecture, but to evaluate how architecture, conditioning, reconstruction accuracy, and deployment constraints interact under a common experimental protocol. We thus follow a standard supervised training and evaluation paradigm widely adopted in neural VA modeling. Models are therefore trained on paired dry/processed audio, covering the available device configurations and evaluated on held-out audio segments under the same parameterization scheme.

\subsection{Dataset and Conditioning Inputs}
\label{sec:dataset}

Experiments are conducted on \textit{pOD-set}, the Parametric Overdrive Pedal Dataset introduced by Dal Rí \textit{et al.}~\cite{dalri2025morphdrive}. The dataset contains multi-instrument recordings, processed through $27$ analog overdrive pedals, each recorded at $36$ parameter settings. These settings correspond to all combinations of six gain positions $G \in \{0, \dots, 5\}$ and six tone positions $T \in \{0, \dots, 5\}$, denoting positions uniformly spaced across the full range of the gain and tone potentiometers, respectively, from $0\%$ to $100\%$ in $20\%$ increments. 
The total duration is approximately $98$ hours. For each pedal, processed files with different parameter configurations are paired with a shared dry input recording.

Preliminary experiments showed that the models achieved comparable validation performance when trained on a reduced portion of each recording, with the full duration yielding negligible additional improvements. Similar observations regarding convergence with limited training data have also been reported in the literature~\cite{dalri2025morphdrive, comunita2025differentiable, esqueda2025antialiased}. Therefore, for computational efficiency, we sample only $40\%$ of the usable duration of each processed file, corresponding to approximately $2$ min $30$ s each. Specifically, non-overlapping sequences of $N=4096$ samples are selected throughout each recording, and a global, pre-computed $70/30$ train-validation split is reused across all settings, ensuring consistency and reproducibility across experiments. The construction of the independent evaluation set is described in Section~\ref{sec:metrics}. All $36$ control configurations are represented in both partitions. Therefore, this protocol evaluates the ability of each conditioned model to reproduce the complete measured parameter space on held-out audio, consistently with the full-grid training paradigm considered in this work. 

For FiLM and t-FiLM, the gain and tone indices are normalized as $G/5$ and $T/5$, respectively, and collected into the conditioning vector $\boldsymbol{\eta}_{G,T} = [G/5,T/5]^{\top}$. Each training example is then written as
\begin{equation}
    \left(\mathbf{x}_i,\;\mathbf{y}_{i,p,G,T},\;\boldsymbol{\eta}_{G,T}\right),
\end{equation}
where $\mathbf{x}_i$ is the $i$th dry input sequence and $\mathbf{y}_{i,p,G,T}$ is the corresponding processed sequence for pedal $p$ at setting $(G,T)$. For z-FiLM, as described in Section~\ref{sec:conditioning}, the conditioning vector is instead a deterministic latent embedding $\mathbf{z}_{p,G,T} \in\mathbb{R}^{C_z}$ associated with each gain-tone setting, where $C_z=8$ is the fixed dimensionality of the VAE latent space, shared across all pedals. The training examples therefore become
\begin{equation}
    \left(\mathbf{x}_i,\;\mathbf{y}_{i,p,G,T},\;\mathbf{z}_{p,G,T}\right)\,.
\end{equation}

\subsection{Benchmarking Rationale}
\label{sec:benchmarking_rationale}
\begin{table*}[t]
\centering
\scriptsize
\caption{Model parameter counts and estimated computational complexity for the benchmarked architectures. MFLOPs are reported for a $2048$-sample forward pass and include the main convolutional, recurrent, linear, FFT, and state-space operations. These estimates characterize arithmetic cost under the considered implementations and should not be interpreted as direct measures of real-time performance.}
\label{tab:model_profile}
\begin{tabular}{llccc}
\toprule
\textbf{Model} &
\textbf{Cond} &
\multicolumn{2}{c}{\textbf{Params}} &
\textbf{MFLOPs} \\
\cmidrule(lr){3-4}
&
&
\textbf{Backbone} &
\textbf{Cond} &
\\
\midrule

\multirow{3}{*}{TCN}
& FiLM   & \multirow{3}{*}{27,809} & 11,360 & 113.93 \\
& t-FiLM &                         & 15,256 & 114.36 \\
& z-FiLM &                         & 13,600 & 113.93 \\

\multirow{3}{*}{GCN}
& FiLM   & \multirow{3}{*}{37,273} & 16,800 & 152.70 \\
& t-FiLM &                         & 19,416 & 153.26 \\
& z-FiLM &                         & 19,040 & 152.71 \\

\multirow{3}{*}{LSTM}
& FiLM   & \multirow{3}{*}{28,657} & 1,680  & 114.24 \\
& t-FiLM &                         & 2,352  & 114.29 \\
& z-FiLM &                         & 1,904  & 114.24 \\

\multirow{3}{*}{GRU}
& FiLM   & \multirow{3}{*}{12,241} & 1,272  & 48.37 \\
& t-FiLM &                         & 2,040  & 48.42 \\
& z-FiLM &                         & 1,496  & 48.37 \\

\multirow{3}{*}{S4D}
& FiLM   & \multirow{3}{*}{29,281} & 4,544  & 83.24 \\
& t-FiLM &                         & 6,376  & 83.42 \\
& z-FiLM &                         & 5,440  & 83.25 \\

\bottomrule
\end{tabular}
\end{table*}

Benchmarking neural audio processors is not straightforward, as it requires carefully balancing accuracy with deployment constraints. Different architectural families do not share a common notion of capacity: parameters in a convolutional kernel, recurrent gate, or state-space model have different implications for memory, latency, and efficiency. Indeed, many previous neural audio-effect studies have reported deployment-related quantities such as receptive field, computational load, or real-time factor, alongside traditional reconstruction metrics~\cite{wright2020real, yeh2024hyper, comunita2023modelling}.

For this reason, we do not enforce an exact parameter match across architectures, as parameter count alone does not carry the same meaning for all model families and may therefore be misleading. Instead, we adopt compact configurations that are broadly consistent with architectures previously used for real-time VA modeling~\cite{damskagg2019real, wright2020real, steinmetz2021efficient, comunita2023modelling, simionato2025comparative}, while considering temporal context and computational complexity across model families. This provides a practical compromise between model capacity and computational load. Consequently, the comparison should not be interpreted as a theoretical iso-parameter analysis of architectural expressiveness. The complementary scaling experiment provided in Section~\ref{sec:ablation} is therefore useful for verifying that the conclusions are not merely determined by an arbitrarily undersized or oversized reference configuration.

Temporal context is also architecture-dependent. In convolutional models, it is determined by the receptive field; in recurrent models, by the hidden state dynamics and reset strategy; and in state-space models, by the system dynamics and state propagation. Similar compromises are common in VA modeling: Damsk{\"a}gg \textit{et al.} selected WaveNet-style configurations by balancing accuracy and computational load~\cite{damskagg2019real}, while Steinmetz and Reiss designed causal TCNs to obtain large receptive fields with reduced computation for real-time dynamic range compression~\cite{steinmetz2021efficient}.

In our comparison, we therefore adopt a common training-window configuration, motivated by the target effect class. Overdrive pedals are short-memory nonlinear systems, and their behavior is mainly dominated by clipping and filtering effects~\cite{pakarinen2011recent, yeh2007simplified}. Each training sequence comprises $N = 4096$ samples, with the first $2048$ samples used as a warmup and the remaining $2048$, corresponding to $42.7$ ms at $48$ kHz, used for loss computation. This provides sufficient context for the convolutional receptive fields while allowing recurrent and state-space models to initialize their states before supervision, following deployment-oriented compromises adopted in previous studies~\cite{damskagg2019real, dalri2025morphdrive, steinmetz2021efficient, massi2025training}.

More specifically, for the TCN and GCN, the convolutional path uses $L=10$ dilated blocks with kernel size $K_\ell=3$ and dilation growth $d_\ell=2^{\ell-1}$, yielding a receptive field of $2047$ samples according to \eqref{eq:rec-field}, covered by the $2048$-sample warmup. For the LSTM and GRU, hidden states are initialized at the beginning of each training sequence. For S4D, the state-space convolution is evaluated over the full training sequence. During inference, all architectures support continuous processing by retaining the necessary temporal context across successive processing blocks, as described in Section~\ref{sec:evaluation}.

Finally, to characterize the computational requirements of the selected configurations, we report the number of trainable parameters and the approximate computational complexity of each architecture. The latter is expressed in millions of floating-point operations (MFLOPs) for a $2048$-sample forward pass, accounting for the main convolutional, recurrent, linear, FFT, and state-space operations, assuming two floating-point operations per multiply-accumulate. These estimates provide an indication of arithmetic complexity, but do not directly characterize execution time or real-time suitability, which also depend on the inference implementation, processing block size, and target hardware. Indeed, previous studies have already assessed the estimated computational cost of both recurrent and convolutional models through dedicated real-time audio-processing implementations~\cite{wright2019real, wright2020real, steinmetz2021efficient}.
A summary of the computational profiles is reported in Table~\ref{tab:model_profile}.

As a preliminary assessment, we also profiled our PyTorch implementations on an Apple M2 CPU using $2048$-sample blocks. Across all configurations, average forward-pass times ranged from $4.49$ to $29.41$ ms (mean: $15.09$ ms), corresponding to real-time factors between $0.105$ and $0.689$ (mean: $0.354$). While all configurations achieved processing times below real-time, these implementation-dependent results should not be interpreted as definitive evidence of real-time deployment suitability, which would indeed require further evaluation within an optimized framework.

\subsection{Objectives and Training Hyperparameters}
\label{sec:training_pipeline}

In line with common practice in related research~\cite{dalri2025morphdrive, simionato2024conditioning, comunita2025differentiable}, the training objective combines a Multi-Resolution Short-Time Fourier Transform (MR-STFT) loss and an Error-to-Signal Ratio (ESR) loss as a simple sum
\begin{equation}
    \label{eq:loss}
    \mathcal{L}_{\mathrm{audio}}
    =
    \mathcal{L}_{\mathrm{ESR}}
    +
    \mathcal{L}_{\mathrm{MRSTFT}}.
\end{equation}
The ESR loss between the target $\mathbf{y}$ and predicted $\hat{\mathbf{y}}$ is computed in the time domain as
\begin{equation}
    \mathcal{L}_{\mathrm{ESR}}=
    \frac{
        \left\lVert \mathbf{y}-\hat{\mathbf{y}} \right\rVert_2^2}
        {
        \left\lVert \mathbf{y} \right\rVert_2^2
        + \epsilon_\mathrm{ESR}},
\end{equation}
where $\epsilon_\mathrm{ESR}=10^{-5}$ is a constant added to prevent numerical instability.

For the MR-STFT term, both $\mathbf{y}$ and $\hat{\mathbf{y}}$ are first processed through a fixed DC blocking high-pass filter, whose $z$-domain transfer function is given by
\begin{equation}
    H(z)=\frac{1-z^{-1}}{1-\alpha z^{-1}}\,,
    \qquad \alpha=0.995\,.
\end{equation}
Denoting the corresponding filtered signals by $\mathbf{y}_\mathrm{pre}$ and $\hat{\mathbf{y}}_\mathrm{pre}$, the MR-STFT loss is then computed over $Q=5$ resolutions as
\begin{equation}
    \mathcal{L}_{\mathrm{MRSTFT}}
    =
    \frac{1}{Q}
    \sum_{q=1}^{Q}
    \left(\mathcal{L}^{(q)}_{\mathrm{lin}}+\mathcal{L}^{(q)}_{\mathrm{log}}\right),
\end{equation}
where
\begin{equation}
    \mathcal{L}^{(q)}_{\mathrm{lin}}=
    \frac{1}{F_qT_q}\left\lVert
        \left\lvert\mathrm{STFT}_q(\mathbf{y}_\mathrm{pre})\right\rvert^2
        -
        \left\lvert\mathrm{STFT}_q(\hat{\mathbf{y}}_\mathrm{pre})\right\rvert^2
    \right\rVert_1\,,
\end{equation}
and
\begin{equation}
    \mathcal{L}^{(q)}_{\mathrm{log}}=
    \frac{1}{F_qT_q}\left\lVert
        \log\!\left(\frac{
            \left\lvert\mathrm{STFT}_q(\mathbf{y}_\mathrm{pre})\right\rvert^2
            +\epsilon_\mathrm{STFT}}{
            \left\lvert\mathrm{STFT}_q(\hat{\mathbf{y}}_\mathrm{pre})\right\rvert^2
            +\epsilon_\mathrm{STFT}} \right)   
    \right\rVert_1.
\end{equation}
Here, $\lvert\mathrm{STFT}_q(\,\cdot\,)\rvert$ represents the magnitude of the Short-Time Fourier Transform (STFT) evaluated at resolution $q$, $F_q$ and $T_q$ the corresponding number of frequency bins and time frames, respectively, and $\lVert\,\cdot\,\rVert_1$ the $L^1$-norm, with $\epsilon_\mathrm{STFT}=10^{-4}$. The five resolutions use FFT and Hann window lengths in $\{1024,512,256,128,64\}$ samples, with a hop size equal to one quarter of the corresponding window length, yielding a $75\%$ overlap between adjacent analysis frames.

Each processing model is trained independently for each pedal and conditioning strategy. We use the Adam optimizer with a learning rate of $10^{-3}$, $\beta_1 = 0.9$, $\beta_2 = 0.999$, and weight decay of $10^{-6}$. Training is performed with a batch size of $48$ for up to $100$ epochs, using early stopping with a patience of $10$ epochs. The same objective defined in~\eqref{eq:loss} is used as the validation score for model selection.

\subsection{Evaluation Protocol and Metrics}
\label{sec:metrics}

For final evaluation, we consider the audio remaining after excluding the selected training and validation windows, including their warmup regions. Since the training and validation windows are distributed throughout the recordings, the held-out audio consists of contiguous intervals of variable length, allowing evaluation on longer uninterrupted sequences, following similar practices in neural audio effect modeling~\cite{wright2020neural, steinmetz2022efficientcomp}. Including an initial $2048$-sample warmup, the resulting test intervals range from $4096$ to $82688$ samples (from $85$ ms to $1.72$ s), with a mean length of $11399$ samples ($237$ ms). Overall, these intervals amount to approximately $2$ min and $40$ s of audio per setting.

Evaluation is performed using the checkpoint achieving the lowest validation score. In addition to the previously defined MR-STFT and ESR metrics, we report Mean Absolute Error (MAE), Mean Squared Error (MSE), and multi-resolution Spectral Convergence (SC). The first two quantify waveform-domain reconstruction errors and are defined as
\begin{equation}
    \label{eq:metrics}
    \mathrm{MAE} = \frac{1}{N}\lVert\mathbf{y}-\hat{\mathbf{y}}\rVert_1\,,\qquad
    \mathrm{MSE} = \frac{1}{N}\lVert\mathbf{y}-\hat{\mathbf{y}}\rVert_2^2\,,
\end{equation}
where $N$ denotes the number of evaluated samples, excluding the initial warmup.

Unlike MR-STFT, SC normalizes spectral differences by the target magnitude, providing a complementary, scale-invariant metric. Following~\cite{yamamoto2020parallel}, it is defined as
\begin{equation}
\mathcal{L}_{\mathrm{SC}} =
\frac{1}{Q}\sum_{q=1}^{Q}
\frac{
\left\|
|\mathrm{STFT}_q(\mathbf{y})| -
|\mathrm{STFT}_q(\hat{\mathbf{y}})|
\right\|_F
}{
\left\|
|\mathrm{STFT}_q(\mathbf{y})|
\right\|_F
},
\label{eq:spectral_convergence}
\end{equation}

where $\lVert\,\cdot\,\rVert_F$ denotes the Frobenius norm, and the $Q = 5$ STFT resolutions are the same as those used for the MR-STFT loss.

Together, these metrics capture complementary aspects of emulation quality in the time and time-frequency domains, with the time-frequency metrics generally exhibiting stronger alignment with perceptual quality~\cite{wright2026predicting}.

\section{Results}
\label{sec:results}

\begin{table*}[t]
\centering
\footnotesize
\caption{Aggregate test-set performance across 27 pedals, reported as mean $\pm$ standard deviation. Values are expressed in units of $10^{-1}$ (MR-STFT), $10^{-2}$ (SC and ESR), $10^{-3}$ (MAE), and $10^{-4}$ (MSE). Lower is better ($\downarrow$). Best and second-best means are shown in \textbf{bold} and \underline{underlined}, respectively.}
\label{tab:aggregate_results}
\begin{tabular}{llccccc}
\toprule
\textbf{Model} &
\textbf{Cond} &
\textbf{MR-STFT} &
\textbf{SC} &
\textbf{ESR} &
\textbf{MAE} &
\textbf{MSE} \\
\midrule
\multirow{3}{*}{TCN}
& FiLM   & $1.22 \pm 0.99$ & $3.73 \pm 1.36$ & $1.36 \pm 1.19$ & $4.51 \pm 3.08$ & $1.19 \pm 1.31$ \\
& t-FiLM & $1.16 \pm 0.90$ & $3.38 \pm 1.12$ & $\underline{0.95 \pm 0.73}$ & $3.76 \pm 2.40$ & $\underline{0.83 \pm 0.85}$ \\
& z-FiLM & $1.25 \pm 1.01$ & $4.45 \pm 2.70$ & $1.39 \pm 1.21$ & $4.56 \pm 3.15$ & $1.21 \pm 1.32$ \\

\multirow{3}{*}{GCN}
& FiLM   & $0.99 \pm 0.79$ & $3.02 \pm 1.10$ & $1.10 \pm 0.92$ & $4.06 \pm 2.68$ & $0.96 \pm 1.04$ \\
& t-FiLM & $0.96 \pm 0.73$ & $2.86 \pm 0.98$ & $\mathbf{0.87 \pm 0.73}$ & $\mathbf{3.48 \pm 2.25}$ & $\mathbf{0.75 \pm 0.81}$ \\
& z-FiLM & $1.02 \pm 0.79$ & $3.79 \pm 2.61$ & $1.12 \pm 0.96$ & $4.04 \pm 2.71$ & $0.98 \pm 1.08$ \\

\multirow{3}{*}{LSTM}
& FiLM   & $1.54 \pm 1.01$ & $7.93 \pm 3.44$ & $1.91 \pm 2.06$ & $5.46 \pm 3.09$ & $1.43 \pm 1.30$ \\
& t-FiLM & $1.72 \pm 1.48$ & $7.64 \pm 5.76$ & $4.61 \pm 8.99$ & $7.44 \pm 6.48$ & $2.94 \pm 6.00$ \\
& z-FiLM & $1.33 \pm 1.07$ & $5.95 \pm 4.53$ & $1.56 \pm 1.13$ & $5.04 \pm 3.41$ & $1.32 \pm 1.34$ \\

\multirow{3}{*}{GRU}
& FiLM   & $1.58 \pm 1.20$ & $7.71 \pm 3.60$ & $1.65 \pm 1.11$ & $5.49 \pm 3.37$ & $1.40 \pm 1.41$ \\
& t-FiLM & $1.59 \pm 1.06$ & $6.18 \pm 4.04$ & $2.84 \pm 3.62$ & $6.45 \pm 5.07$ & $1.88 \pm 2.02$ \\
& z-FiLM & $1.35 \pm 1.09$ & $5.56 \pm 4.38$ & $1.42 \pm 1.14$ & $4.90 \pm 3.32$ & $1.25 \pm 1.30$ \\

\multirow{3}{*}{S4D}
& FiLM   & $\mathbf{0.83 \pm 0.61}$ & $\mathbf{2.63 \pm 0.96}$ & $1.19 \pm 1.17$ & $4.02 \pm 2.57$ & $1.02 \pm 1.23$ \\
& t-FiLM & $\underline{0.88 \pm 0.70}$ & $\underline{2.69 \pm 1.27}$ & $0.97 \pm 0.85$ & $\underline{3.75 \pm 2.49}$ & $0.84 \pm 0.91$ \\
& z-FiLM & $0.99 \pm 1.04$ & $3.49 \pm 2.46$ & $1.32 \pm 1.23$ & $4.49 \pm 3.56$ & $1.20 \pm 1.44$ \\
\bottomrule
\end{tabular}
\end{table*}
\begin{figure}[t]
    \centering
    \subfloat[\texttt{KOT}.
    $\mathrm{MAE}=6.98\times10^{-4}$,
    $\mathrm{ESR}=3.27\times10^{-4}$.]{
        \centering
        \includegraphics[width=0.8\linewidth]{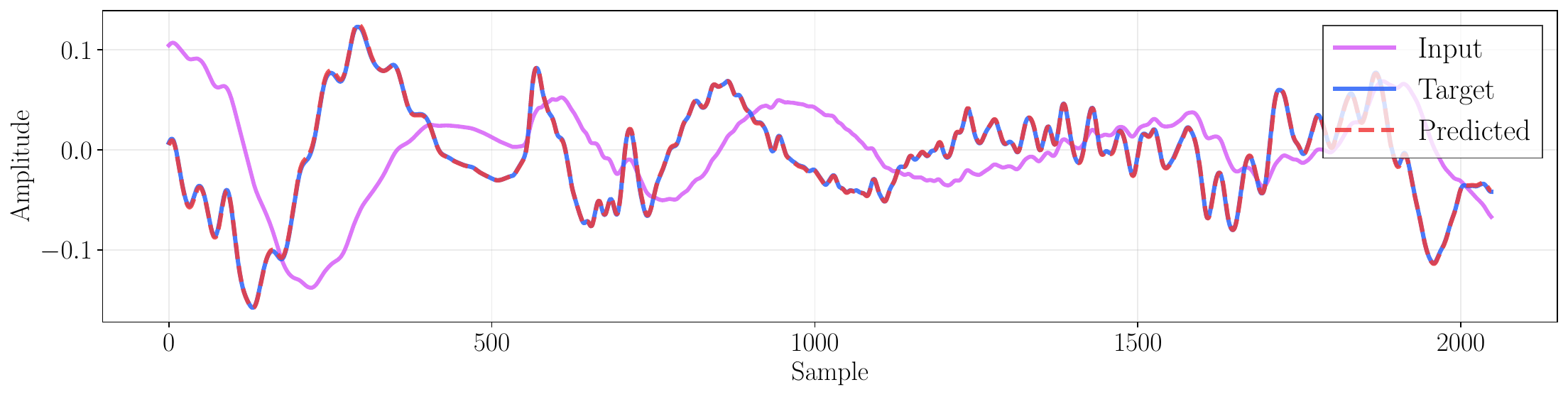}
        \label{fig:waveforms_kot}
    }
    \vspace{0.5em}
    \subfloat[\texttt{PLU}.
    $\mathrm{MAE}=1.95\times10^{-3}$,
    $\mathrm{ESR}=1.44\times10^{-3}$.]{
        \centering
        \includegraphics[width=0.8\linewidth]{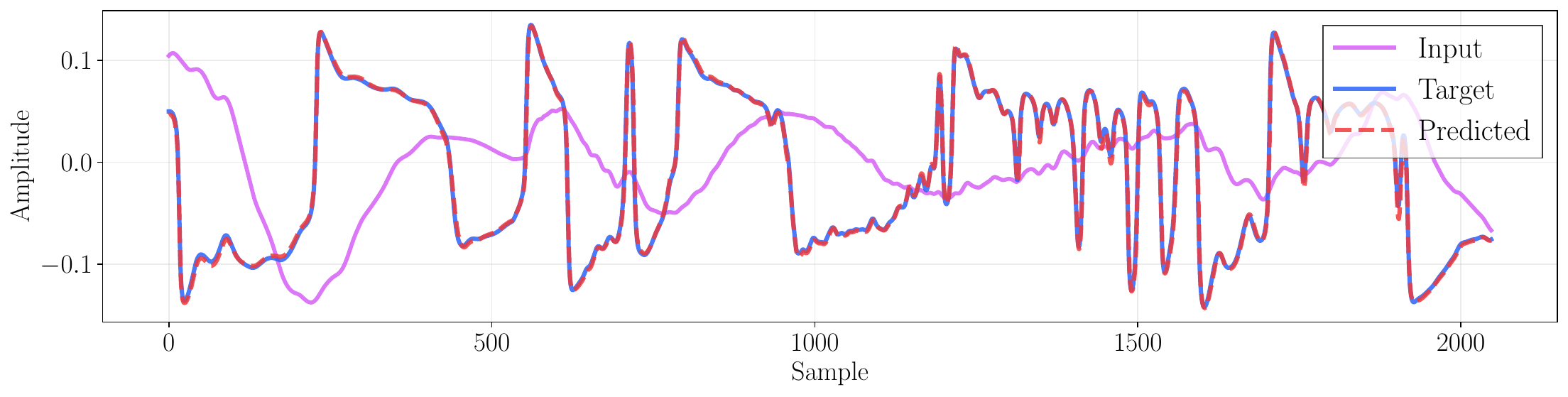}
        \label{fig:waveforms_plu}
    }
    \vspace{0.5em}
    \subfloat[\texttt{ZOI}.
    $\mathrm{MAE}=1.35\times10^{-2}$,
    $\mathrm{ESR}=5.39\times10^{-3}$.]{
        \centering
        \includegraphics[width=0.8\linewidth]{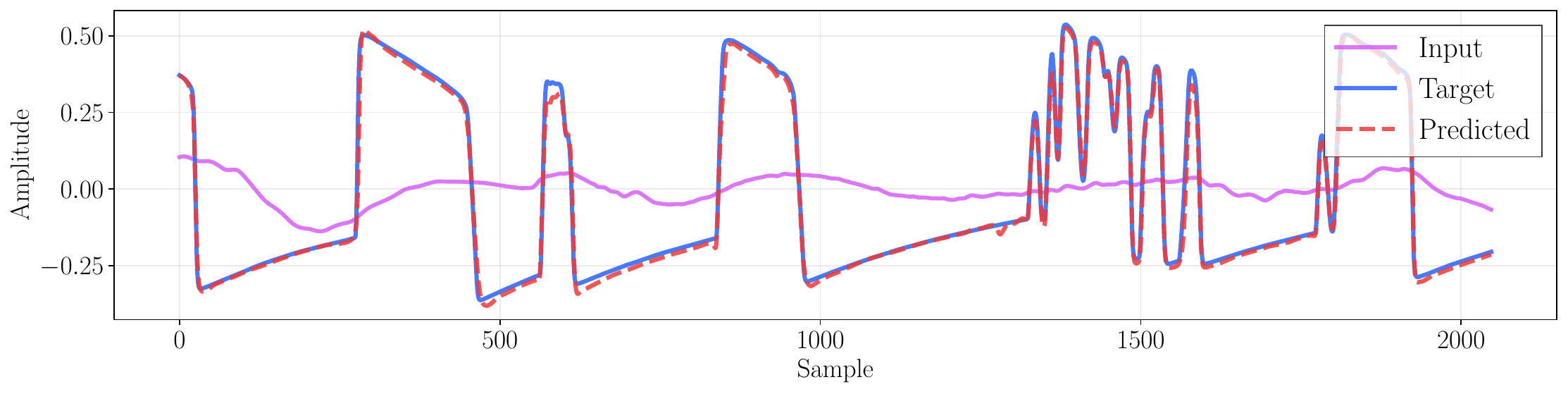}
        \label{fig:waveforms_zoid}
    }
    \vspace{0.5em}
    \caption{Superimposed input, target, and predicted waveform chunks for three selected pedals. Each panel shows the same 2048-sample test excerpt, following 2048 samples of warmup, with predictions generated by the corresponding S4D model with FiLM conditioning at the setting $G=5$, $T=4$. Differences in the apparent input-waveform amplitude are due to plot-specific amplitude rescaling.}
    \label{fig:waveforms}
\end{figure}
\begin{figure}[t]
    \centering
    \subfloat[\texttt{KOT}.
    $\mathrm{MR\text{-}STFT}=1.08\times10^{-2}$,
    $\mathrm{SC}=1.06\times10^{-2}$.]{
        \centering
        \includegraphics[width=0.8\linewidth]{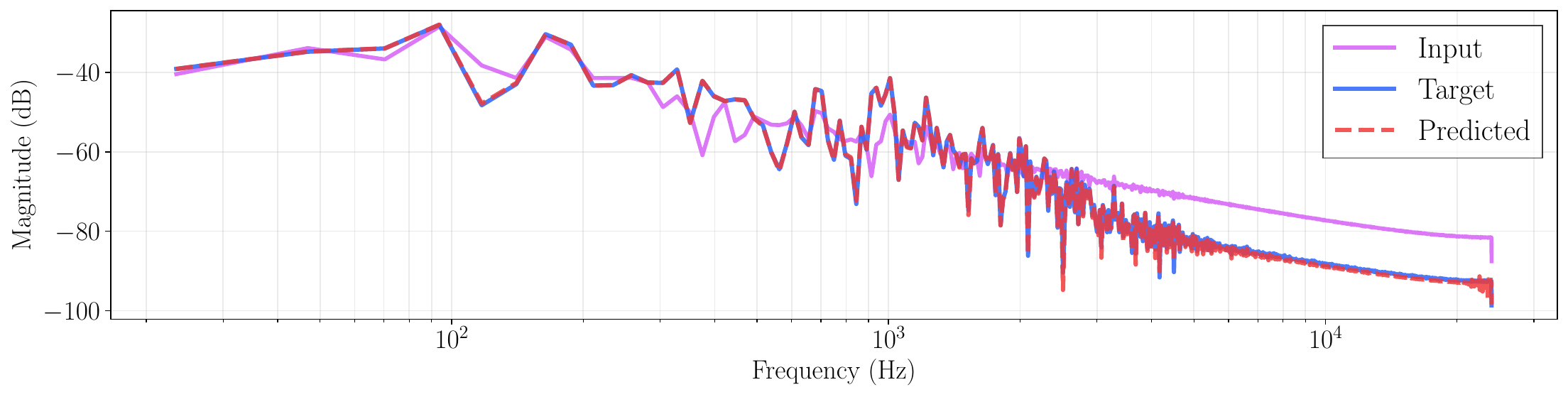}
        \label{fig:fft_kot}
    }
    \vspace{0.5em}
    \subfloat[\texttt{PLU}.
    $\mathrm{MR\text{-}STFT}=8.35\times10^{-2}$,
    $\mathrm{SC}=1.96\times10^{-2}$.]{
        \centering
        \includegraphics[width=0.8\linewidth]{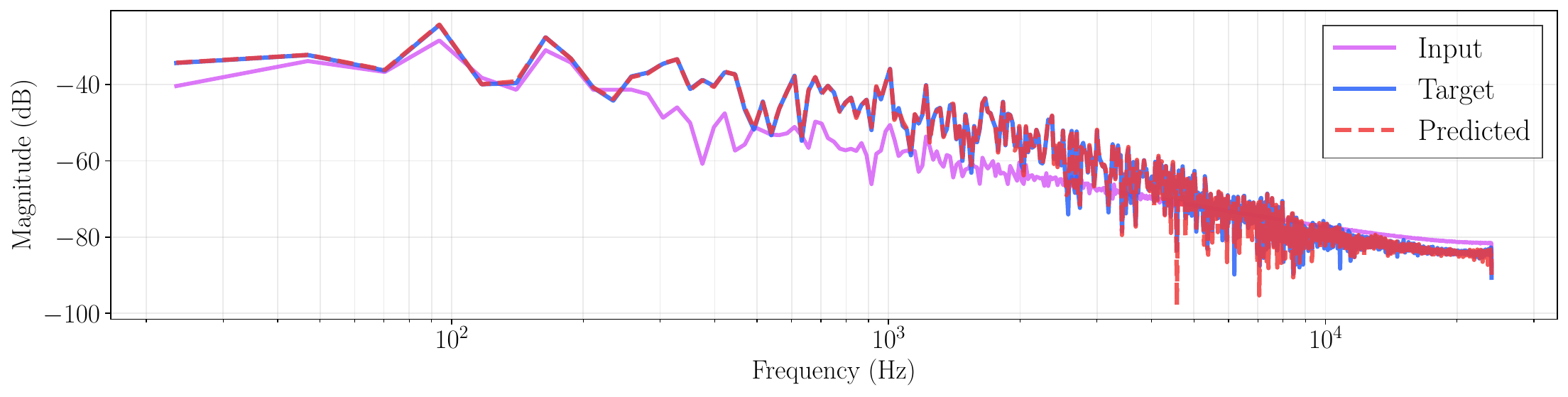}
        \label{fig:fft_plu}
    }
    \vspace{0.5em}
    \subfloat[\texttt{ZOI}.
    $\mathrm{MR\text{-}STFT}=9.15\times10^{-1}$,
    $\mathrm{SC}=4.10\times10^{-2}$.]{
        \centering
        \includegraphics[width=0.8\linewidth]{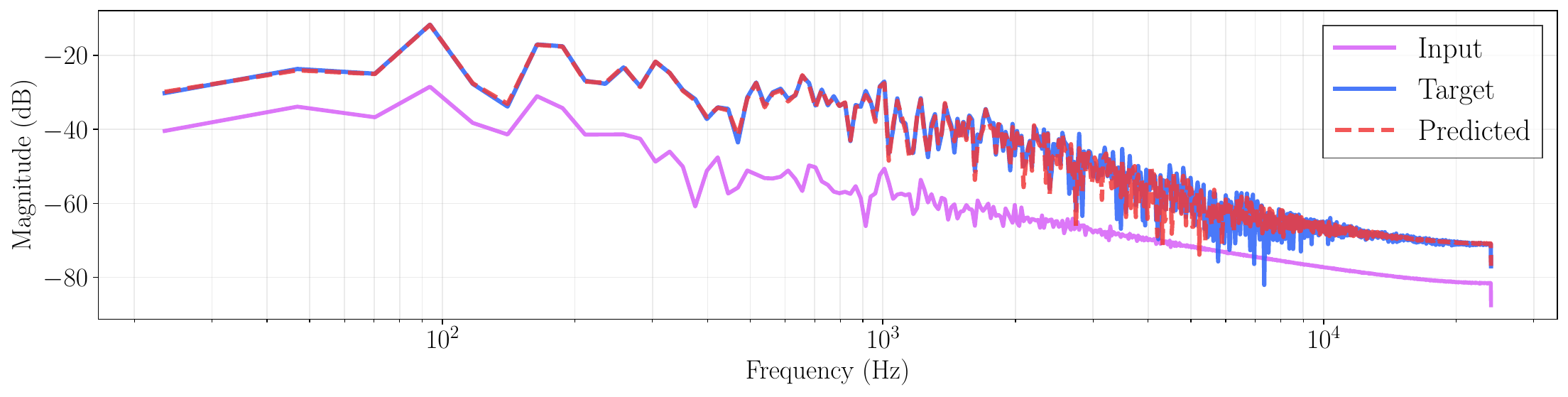}
        \label{fig:fft_zoid}
    }
    \vspace{0.5em}
    \caption{
    Superimposed input, target, and predicted FFT magnitude spectra corresponding to the waveform excerpts in Figure~\ref{fig:waveforms}. Each panel uses the same 2048-sample excerpt, with predictions generated by the corresponding S4D model with FiLM conditioning at $G=5$, $T=4$. Differences in the apparent input-spectrum magnitude are due to plot-specific amplitude rescaling.
    }
    \label{fig:fft}
\end{figure}

Aggregate performance is reported in Table~\ref{tab:aggregate_results}, while detailed per-pedal metrics are provided in Appendix~\ref{app:per_pedal_results}. Throughout the figures, appendix tables, and related discussion, individual pedals are identified by three-character codes.

Overall, the results reveal a clear interaction between processing architecture and conditioning mechanism. Compared with standard FiLM, t-FiLM improves all five metrics for TCN and GCN, as well as the waveform-domain metrics for S4D. For GCN, average ESR decreases from $1.10$ to $0.87$, while MSE decreases from $0.96$ to $0.75$, in the scaled units of Table~\ref{tab:aggregate_results}. However, t-FiLM is less effective for recurrent architectures, which occasionally exhibit substantial reconstruction errors. This suggests that introducing recurrence into the conditioning mechanism is not necessarily advantageous when temporal dependencies are already represented by the backbone.

A different behavior emerges with z-FiLM. Although it generally does not improve upon standard FiLM for convolutional and state-space architectures, it consistently reduces all five aggregate errors of LSTM and GRU. For instance, GRU achieves a reduction in average SC from $7.71$ to $5.56$, alongside improvements in all waveform-domain metrics.
These findings indicate that the learned latent representation can be particularly useful for recurrent models, emphasizing the importance of considering the conditioning strategy and processing backbone jointly.

Regarding processing architectures, S4D and GCN emerge as the strongest overall candidates, although their relative performance depends on the evaluation metric. S4D with standard FiLM achieves the lowest aggregate MR-STFT ($0.83\pm0.61$) and SC ($2.63\pm0.96$), whereas GCN with t-FiLM obtains the lowest ESR ($0.87\pm0.73$), MAE ($3.48\pm2.25$), and MSE ($0.75\pm0.81$). TCN with t-FiLM also remains competitive, particularly in waveform reconstruction. These results suggest that the considered state-space configuration is particularly effective at reproducing spectral characteristics, while gated convolutional processing provides stronger waveform-domain accuracy. Nevertheless, the relatively modest differences between the strongest configurations indicate that computational requirements should also be considered when selecting an architecture.


The standard deviations in Table~\ref{tab:aggregate_results} further highlight substantial differences in reconstruction difficulty across devices. While some pedals are reproduced accurately by most configurations, others remain challenging even for the best-performing architectures. Furthermore, certain devices benefit substantially from architectural changes, whereas others respond more favorably to different conditioning strategies. These observations suggest that reconstruction difficulty depends on the interaction between device characteristics and model capabilities.

To illustrate these differences, Figures~\ref{fig:waveforms} and~\ref{fig:fft} provide representative waveform and spectral comparisons for three selected devices, \texttt{KOT}, \texttt{PLU}, and \texttt{ZOI}, illustrating different degrees of nonlinear signal transformation. The examples progress from relatively mild processing to more strongly clipped and compressed responses. While the less aggressive response is reproduced more closely, waveform and spectral mismatches become more evident for the stronger transformations, particularly in their harmonic structure. These examples illustrate the varying difficulty of modeling nonlinear effects, although the complete results indicate that reconstruction error does not necessarily increase monotonically with transformation complexity.

\subsection{Ablation}
\label{sec:ablation}
\begin{figure}[t]
    \centering
    \includegraphics[width=0.9\linewidth]{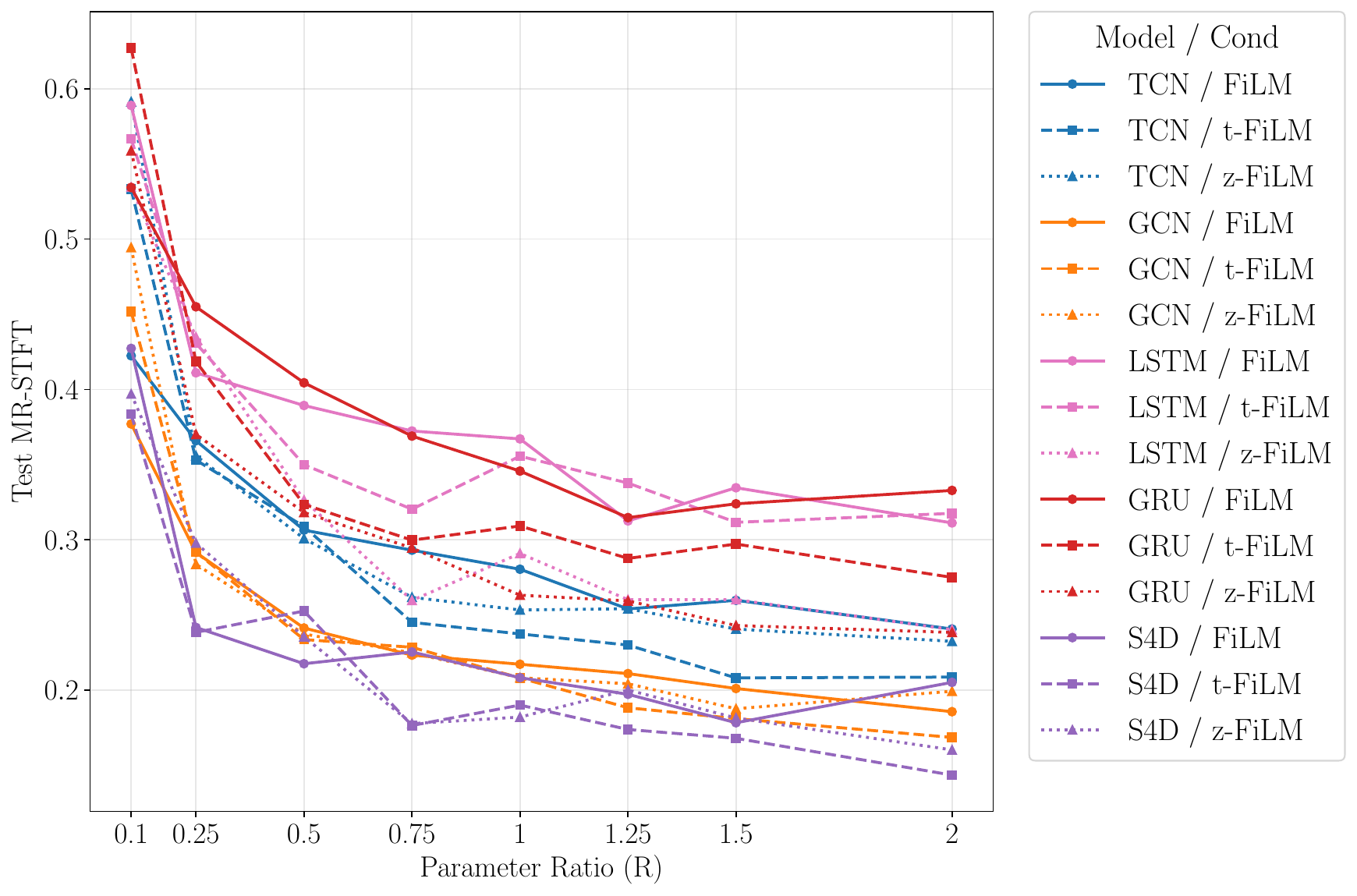}
    \caption{Test MR-STFT metric as a function of the parameter ratio $R$ with respect to the final configuration adopted in the benchmark, shown for each model and conditioning type. Each point represents the average over three training runs for each configuration and over three selected pedals, corresponding to the overall worst, average, and best benchmark cases.}
    \label{fig:ablation_ratio}
\end{figure}

In Section~\ref{sec:benchmarking_rationale}, we discuss several factors that hamper direct and fair comparisons between each model, including architectural differences, computational complexity, and model capacity. Since the final configurations are selected by jointly considering these factors, we complement the benchmark with an ablation study investigating the relationship between model size and performance. Figure \ref{fig:ablation_ratio} reports the MR-STFT metric as a function of model size, measured in terms of the number of trainable parameters. 

The ablation is performed on three pedals selected to represent different levels of reconstruction difficulty in the benchmark results discussed in Section~\ref{sec:results}: \texttt{KOT}, \texttt{PLU}, and \texttt{ZOI}, corresponding to relatively low, intermediate, and high reconstruction errors, respectively. To keep the experimental scope manageable, we adopt a fixed $70/15/15\%$ train-validation-test partition of the selected audio, retaining the same training subset as in the main benchmark and dividing the remaining portion equally between validation and testing. All configurations are trained and evaluated on $2048$-sample sequences. For each pedal, processing architecture, conditioning strategy, and parameter ratio, we train three independent instances using different random initializations. The reported MR-STFT values are averaged over the three training runs and the three selected pedals. Model sizes are scaled according to fixed ratios $R \in \{0.1, 0.25, 0.5, 0.75, 1, 1.25, 1.5, 2\}$ relative to the reference configurations adopted in the main benchmark. For the convolutional architectures, the receptive field is kept unchanged as model capacity varies.

Overall, the models exhibit a saturating trend as their size increases, with a clear point of diminishing returns around $R=1$. Although individual curves exhibit some variability, these results suggest that the adopted configurations provide a favorable trade-off between reconstruction accuracy and model complexity, supporting the hyperparameter choices described in Section~\ref{sec:benchmarking_rationale}.

\section{Discussion}
\label{sec:discussion}

Previous work has shown that black-box models can effectively emulate nonlinear audio circuits with real-time or near-real-time performance~\cite{damskagg2019real, wright2019real, wright2020real, steinmetz2021efficient, comunita2023modelling, simionato2024conditioning, yeh2024hyper}. However, as summarized in Table~\ref{tab:background_methods}, these studies differ in several aspects, including the number of devices, parameter sampling, conditioning strategies, and evaluation metrics. Direct comparisons across studies are therefore inherently difficult. By evaluating five backbones and three FiLM-style conditioning mechanisms on the same $27$ pedals and $36$ settings, the present benchmark reduces these confounding factors and allows architecture- and conditioning-dependent trends to be identified more reliably.

The most consistent outcome for the convolutional backbones is the advantage of t-FiLM over static FiLM, with improvements across all five aggregate metrics for TCN and GCN. For S4D, t-FiLM improves ESR, MAE, and MSE, whereas its benefits are less
consistent for recurrent architectures. This is consistent with previous work showing that time-varying feature modulation can improve neural modeling of nonlinear and level-dependent effects~\cite{comunita2023modelling, gu2025solid}. In our case, this advantage is observed even for overdrives, which typically exhibit relatively short-term temporal dependencies~\cite{martinez2020deep, yeh2024hyper}. This suggests that temporal modulation introduced by t-FiLM provides  useful input-dependent adaptation beyond static conditioning on device controls, although its effectiveness depends on the processing backbone.

The backbone comparison is metric-dependent. GCN+t-FiLM obtains the best aggregate ESR, MAE, and MSE, while S4D with FiLM achieves the best aggregate MR-STFT and SC. This suggests that gated convolutional blocks are particularly effective at reproducing local waveform-domain nonlinearities, in line with WaveNet-style gated activations~\cite{van2016wavenet, comunita2023modelling}. Conversely, the learned state-space convolutional kernels of S4D may contribute to its stronger spectral reconstruction performance~\cite{gu2022train, gu2022parameterization, simionato2025comparative}. This distinction highlights the importance of selecting architectures according to the desired balance between spectral fidelity and waveform-domain accuracy.

The z-FiLM results are more architecture-dependent. Latent conditioning has recently been explored in cross-setting and cross-circuit approaches, where learned embeddings encode response characteristics beyond conventional control parameters~\cite{dalri2025morphdrive, dalri2026prism}. In our benchmark, however, each model is trained on a single device, whose control space is already densely sampled and low-dimensional. Under these conditions, z-FiLM improves all five aggregate metrics for LSTM and GRU, but does not consistently outperform direct gain/tone conditioning for TCN, GCN, or S4D. Its variable performance across architectures and devices suggests that the usefulness of the learned latent representation depends on both the processing backbone and the target effect. Nevertheless, we still support that latent conditioning may be useful for cross-device interpolation or few-shot scenarios, up to more creative and less simulation-oriented approaches~\cite{dalri2025morphdrive}.

Regarding computational complexity, the compared architectures exhibit different trade-offs between parameter count, estimated arithmetic cost, and reconstruction accuracy.
In particular, recurrent models retain relatively low computational requirements despite their generally weaker aggregate reconstruction performance, while S4D offers a favorable complexity--accuracy compromise compared with the considered convolutional architectures.
Recurrent backbones therefore remain relevant for deployment scenarios where computational efficiency or a small model footprint is a priority~\cite{chowdhury2021rtneural, stefani2022comparison}. Furthermore, their model size can be reduced without imposing a fixed finite receptive field, as temporal information is propagated through hidden states.
Importantly, the reported operation counts cannot be directly translated into real-time performance, which depends on the specific inference implementation, hardware, and processing strategy~\cite{chowdhury2021rtneural, franchino2026compiling}. Previous studies have demonstrated the computational efficiency of recurrent models in real-time amplifier and distortion modeling~\cite{wright2019real, wright2020real}.

Finally, the substantial per-pedal variability shows that VA modeling is indeed a complex and not uniform task, even within a single effect family. Broadly speaking, although overdrive pedals share similar functional blocks, they differ in clipping topology, tone shaping, operating points, and gain staging~\cite{pakarinen2009review, yeh2007simplified}, which can translate into very different input-output relationships. Consequently, benchmarks based on only one or two devices may conflate architectural performance with circuit-specific behavior, potentially limiting the generalizability of their conclusions. The use of \textit{pOD-set}, which includes a variety of analog circuits spanning different timbral characteristics, makes this variability explicit, and supports more comprehensive benchmarking across a representative device family~\cite{dalri2025morphdrive}. Still, objective metrics remain only partial indicators of emulation quality, motivating future perceptual evaluation and perceptually weighted objectives~\cite{torcoli2021objective, wright2020perceptual, wright2026predicting}. 

Overall, these findings indicate that the effectiveness of conditioning strongly depends on the processing backbone and highlight the importance of standardized datasets, shared evaluation metrics, and deployment-aware reporting for reliable progress in parametric neural VA modeling.

\section{Conclusion}
\label{sec:conclusion}

In this paper, we presented an extensive benchmark on $27$ overdrive analog pedals from the whole \textit{pOD-set} dataset in the context of VA modeling; for each pedal, we trained all combinations of processing backbones and FiLM-based conditioning methods currently applied in relative VA literature, for a total of $405$ models. 
By doing so, we provided an exhaustive summary of the existing methods, applied under a shared evaluation protocol and uniform experimental setting.

The results show clear aggregate trends, while also revealing relevant architecture-device coupling. Overall, t-FiLM provides the most consistent improvements, especially when combined with convolutional or state-space backbones. GCN achieves the strongest waveform-domain performance, whereas S4D offers better spectral accuracy and computational efficiency. Still, tiny LSTMs and GRUs remain competitive for several individual pedals and conditioning configurations, showing that their recurrent formulation can still be advantageous for specific applications. Similarly, z-FiLM provides selective improvements for particular pedals, although with lower consistency than t-FiLM. These findings suggest that model selection should account not only for average accuracy, but also for the characteristics of the target device, the chosen conditioning strategy, and the computational constraints of the intended application.

The benchmark introduced in this work also provides a structured basis for extending the analysis toward perceptual evaluation, potentially considering real playing-based tests, and broader conditioning scenarios, including, for instance, cross-device modeling or sparse-setting adaptation. Such developments would complement the present objective benchmark by investigating how the observed architectural differences translate into perceptual quality, interaction, and generalization.

\section*{Declarations}
\hypersetup{bookmarksdepth=1}

\bmhead{Availability of data and materials}
The Parametric Overdrive Pedal Dataset (\textit{pOD-set}) analyzed in this study is publicly available on Zenodo at \href{https://doi.org/10.5281/zenodo.15389653}{10.5281/zenodo.15389653} and is described in Dal Rí et al.~\cite{dalri2025morphdrive}.

\bmhead{Competing interests}
The authors declare that they have no competing interests.

\bmhead{Funding}
Not applicable.

\bmhead{Authors' contributions}
FADR, OM, RG, AB, and NC conceptualized the study. FADR developed the software, conducted the experiments, and wrote the original draft. AB and NC supervised the work. All authors reviewed and edited the manuscript and approved the final version.

\bmhead{Acknowledgements} 
Not applicable.

\hypersetup{bookmarksdepth=3}

\newpage

\begin{appendices}

\section{Per-Pedal Results}
\label{app:per_pedal_results}

This appendix reports the complete per-pedal test metrics for all $405$ model configurations, grouped by conditioning mechanism in Tables~\ref{results_film}, \ref{results_tfilm}, and \ref{results_zfilm}. The same three-character pedal codes are used throughout. These results complement the aggregate analysis in Section~\ref{sec:results}, highlighting architecture-dependent behavior, conditioning-specific improvements, and differences in modeling difficulty across devices.

\subsection{FiLM Conditioning}

The FiLM results in Table~\ref{results_film} reveal a distinction between spectral and waveform reconstruction accuracy. S4D achieves the lowest average MR-STFT, SC, and MAE, whereas GCN obtains the lowest average ESR and MSE. S4D also accounts for $83$ of the $135$ individual pedal--metric minima, compared with $44$ for GCN. The recurrent architectures are generally less competitive, although LSTM achieves the lowest waveform errors for \texttt{MOF}, while GRU performs particularly well for \texttt{PLU}.

The advantage of S4D is especially evident for \texttt{385}, \texttt{BEE}, and \texttt{ZOI}, where it outperforms all other architectures across all five metrics. Conversely, GCN performs particularly well for \texttt{CHI}, \texttt{JAN}, and \texttt{WES}, especially in waveform-domain reconstruction. These examples illustrate how architectural performance may depend on the target device and may not be equally reflected by spectral and waveform metrics.

\subsection{t-FiLM Conditioning}

Under t-FiLM conditioning (Table~\ref{results_tfilm}), GCN becomes the most consistently competitive architecture, achieving the lowest average ESR, MAE, and MSE. It also obtains $69$ of the $135$ individual pedal--metric minima and ranks first for $20$ of the $27$ pedals when averaging architecture ranks across all five metrics. S4D remains strongest on average for MR-STFT and SC, while TCN becomes more competitive than under standard FiLM.

However, t-FiLM exhibits substantial architecture-dependent variability. Some recurrent configurations produce unusually large errors, including LSTM on \texttt{BLU} and \texttt{KOT}, and GRU on \texttt{GLA} and \texttt{JAN}. For example, LSTM's ESR on \texttt{BLU} increases from $1.81$ under FiLM to $45.71$ under t-FiLM, while GRU's ESR on \texttt{GLA} increases from $0.38$ to $17.70$ (in the scaled table units). Conversely, \texttt{385} provides an interesting example of favorable architecture--conditioning interaction: S4D achieves the lowest errors across all five metrics under FiLM, whereas GCN takes the lead under t-FiLM. These cases suggest that temporal modulation can interact differently with convolutional, recurrent, and state-space processing.

\subsection{z-FiLM Conditioning}

The z-FiLM results in Table~\ref{results_zfilm} retain a similar architectural distinction: S4D achieves the lowest average spectral errors, while GCN leads in ESR, MAE, and MSE. However, recurrent architectures become more competitive than under standard FiLM, with z-FiLM reducing the average values of all five metrics for both LSTM and GRU. For example, LSTM's SC on \texttt{FEL} decreases from $11.78$ to $4.10$, while its ESR on \texttt{HON} decreases from $11.02$ to $3.25$. Conversely, improvements are less consistent for convolutional and state-space architectures.

Some device-specific limitations also emerge. For \texttt{SIL}, z-FiLM produces substantially higher SC than standard FiLM across all architectures, despite relatively low waveform errors. Similarly, models of \texttt{BEE} perform markedly better under t-FiLM than under z-FiLM, particularly with S4D. These observations suggest that the usefulness of the learned latent representation depends on both the processing architecture and the target device, without providing uniform improvements over direct control conditioning.

\subsection{Cross-Table Observations}

Across the $675$ paired pedal--architecture--metric comparisons, t-FiLM improves upon standard FiLM in $478$ cases ($70.8\%$). These improvements are particularly consistent for TCN, GCN, and S4D, for which t-FiLM reduces average ESR and MSE by approximately $23.4\%$ and $23.8\%$, respectively. Nevertheless, the large errors of some recurrent configurations outweigh these gains in the overall means: considering all architectures, t-FiLM improves average SC by $9.1\%$, but increases the other four metrics. Its advantages are therefore widespread but not equally robust across architectural families.

Compared with FiLM, z-FiLM improves $401$ of the $675$ paired comparisons ($59.4\%$), yielding modest reductions in average MR-STFT ($3.4\%$), SC ($7.1\%$), ESR ($5.7\%$), MAE ($2.2\%$), and MSE ($0.7\%$). Unlike t-FiLM, these improvements are largely associated with recurrent architectures, while S4D generally performs better with standard FiLM. This complementary behavior suggests that conditioning effectiveness depends strongly on the processing backbone.

The inclusion of SC also provides a complementary assessment of spectral reconstruction accuracy, with normalization by the target spectral magnitude allowing comparisons across devices with different output levels. For example, under FiLM with S4D, \texttt{ZOI} exhibits substantially higher MR-STFT than \texttt{CHI} ($2.05$ versus $0.50$), but lower SC ($2.38$ versus $3.40$). Similarly, \texttt{WES} exhibits over five times the MR-STFT of \texttt{SIL} ($1.30$ versus $0.25$), despite having nearly identical SC ($2.47$ versus $2.50$). Conversely, under z-FiLM, \texttt{SIL} exhibits a marked increase in SC relative to FiLM ($13.31$ versus $2.50$ for S4D), while ESR remains comparable ($0.24$ versus $0.21$). These discrepancies demonstrate that absolute spectral errors and normalized spectral differences can lead to substantially different interpretations of reconstruction quality, supporting the use of complementary metrics when comparing devices with different output levels.

Finally, some device-dependent tendencies remain consistent across conditioning methods. \texttt{KTR}, \texttt{TUB}, and \texttt{DUM} generally exhibit low errors, while \texttt{MOF} remains particularly challenging according to ESR and MSE. The persistence of these differences across architectures suggests that part of the reconstruction difficulty is associated with the target devices, although their relative ranking depends on the selected metric.

\begin{sidewaystable*}[p]
\centering
\tiny
\setlength{\tabcolsep}{3pt}
\renewcommand{\arraystretch}{1.0}
\caption{Test metrics for models trained on individual pedals using \textbf{FiLM} conditioning. Lower is better ($\downarrow$). F: MR-STFT x$10^{-1}$; S: spectral convergence x$10^{-2}$; E: ESR x$10^{-2}$; A: MAE x$10^{-3}$; M: MSE x$10^{-4}$.}
\label{results_film}
\begin{tabular}{l*{25}{r}}
\toprule
& \multicolumn{5}{c}{TCN} & \multicolumn{5}{c}{GCN} & \multicolumn{5}{c}{LSTM} & \multicolumn{5}{c}{GRU} & \multicolumn{5}{c}{S4D} \\
\cmidrule(lr){2-6}\cmidrule(lr){7-11}\cmidrule(lr){12-16}\cmidrule(lr){17-21}\cmidrule(lr){22-26}
Pedal & F & S & E & A & M & F & S & E & A & M & F & S & E & A & M & F & S & E & A & M & F & S & E & A & M \\
\midrule
385 & 3.49 & 7.46 & 1.77 & 8.26 & 2.06 & 2.80 & 5.96 & 1.17 & 6.57 & 1.36 & 4.42 & 9.74 & 2.40 & 10.78 & 2.80 & 5.42 & 12.11 & 3.85 & 13.83 & 4.49 & 2.45 & 5.48 & 0.97 & 6.12 & 1.13 \\
ACQ & 1.25 & 4.56 & 1.57 & 5.09 & 1.10 & 0.91 & 3.18 & 1.18 & 4.25 & 0.83 & 2.11 & 9.72 & 2.16 & 6.89 & 1.52 & 1.70 & 9.20 & 1.75 & 5.89 & 1.23 & 0.88 & 2.98 & 1.27 & 4.45 & 0.89 \\
FEL & 0.75 & 4.54 & 1.01 & 2.21 & 0.21 & 0.64 & 3.81 & 0.89 & 2.08 & 0.18 & 1.13 & 11.78 & 1.49 & 2.88 & 0.30 & 0.93 & 9.19 & 1.25 & 2.68 & 0.26 & 0.57 & 3.53 & 0.95 & 2.11 & 0.19 \\
RUM & 3.36 & 5.72 & 1.36 & 10.69 & 2.71 & 2.63 & 4.38 & 1.25 & 9.78 & 2.49 & 2.90 & 5.25 & 1.71 & 11.76 & 3.40 & 3.04 & 5.25 & 1.77 & 12.00 & 3.52 & 1.87 & 2.72 & 1.37 & 9.72 & 2.71 \\
BLU & 1.12 & 3.37 & 1.92 & 4.68 & 1.34 & 0.89 & 2.91 & 1.54 & 4.21 & 1.08 & 1.77 & 11.69 & 1.81 & 5.32 & 1.27 & 2.12 & 9.33 & 1.85 & 5.25 & 1.30 & 0.97 & 2.84 & 1.68 & 4.29 & 1.17 \\
CHI & 0.63 & 4.44 & 3.57 & 4.12 & 1.32 & 0.52 & 3.88 & 2.58 & 4.01 & 0.96 & 0.97 & 8.29 & 4.56 & 5.21 & 1.69 & 0.85 & 6.59 & 2.98 & 4.58 & 1.11 & 0.50 & 3.40 & 2.97 & 4.20 & 1.10 \\
DUM & 0.73 & 2.93 & 0.52 & 2.57 & 0.26 & 0.55 & 2.17 & 0.35 & 2.19 & 0.17 & 0.69 & 4.45 & 0.60 & 3.41 & 0.30 & 0.83 & 5.24 & 0.52 & 2.92 & 0.26 & 0.43 & 1.79 & 0.34 & 2.17 & 0.17 \\
GLA & 0.35 & 1.86 & 0.35 & 2.02 & 0.19 & 0.30 & 1.56 & 0.31 & 1.97 & 0.17 & 0.59 & 4.95 & 0.48 & 2.67 & 0.26 & 0.47 & 4.37 & 0.38 & 2.28 & 0.20 & 0.24 & 1.37 & 0.31 & 1.98 & 0.17 \\
HON & 0.49 & 4.33 & 1.49 & 2.66 & 0.55 & 0.44 & 4.10 & 1.27 & 2.66 & 0.47 & 1.49 & 17.85 & 11.02 & 7.38 & 4.06 & 0.64 & 9.23 & 1.59 & 3.27 & 0.59 & 0.39 & 3.77 & 1.29 & 2.63 & 0.48 \\
JAN & 0.48 & 2.47 & 0.50 & 2.22 & 0.23 & 0.38 & 1.82 & 0.43 & 2.12 & 0.20 & 0.86 & 6.55 & 0.76 & 3.15 & 0.35 & 0.67 & 4.84 & 0.64 & 3.22 & 0.30 & 0.35 & 1.68 & 0.48 & 2.42 & 0.22 \\
KOT & 0.17 & 1.60 & 0.25 & 0.66 & 0.04 & 0.14 & 1.27 & 0.18 & 0.59 & 0.03 & 0.45 & 6.58 & 1.05 & 1.83 & 0.17 & 0.56 & 6.04 & 1.03 & 1.65 & 0.17 & 0.12 & 1.12 & 0.18 & 0.61 & 0.03 \\
KTR & 0.34 & 2.47 & 0.40 & 1.46 & 0.09 & 0.30 & 2.35 & 0.34 & 1.44 & 0.08 & 0.86 & 13.32 & 1.33 & 2.81 & 0.31 & 0.79 & 12.50 & 1.08 & 2.54 & 0.25 & 0.26 & 2.16 & 0.33 & 1.47 & 0.08 \\
LIG & 0.55 & 2.68 & 0.35 & 1.44 & 0.13 & 0.46 & 2.11 & 0.19 & 1.14 & 0.07 & 0.87 & 8.50 & 0.56 & 2.45 & 0.22 & 1.10 & 12.64 & 1.18 & 3.94 & 0.45 & 0.27 & 1.69 & 0.17 & 1.18 & 0.06 \\
MOF & 2.10 & 5.31 & 5.50 & 10.18 & 5.28 & 1.83 & 4.23 & 4.08 & 8.96 & 3.92 & 2.33 & 5.18 & 3.91 & 8.95 & 3.76 & 3.20 & 6.98 & 5.14 & 10.34 & 4.94 & 1.44 & 2.88 & 5.59 & 9.30 & 5.37 \\
OCD & 0.99 & 3.13 & 0.62 & 4.03 & 0.61 & 0.80 & 2.63 & 0.54 & 3.79 & 0.53 & 1.11 & 4.63 & 0.67 & 4.30 & 0.66 & 1.06 & 5.07 & 0.69 & 4.75 & 0.68 & 0.73 & 2.60 & 0.64 & 4.36 & 0.63 \\
BEE & 2.40 & 4.10 & 0.78 & 8.29 & 1.69 & 1.98 & 3.12 & 0.60 & 7.04 & 1.31 & 2.71 & 6.83 & 1.32 & 10.98 & 2.89 & 2.06 & 6.19 & 0.99 & 9.43 & 2.16 & 1.49 & 2.21 & 0.46 & 5.85 & 1.01 \\
ZOI & 3.11 & 3.43 & 1.08 & 8.54 & 2.90 & 2.61 & 2.86 & 0.87 & 7.54 & 2.33 & 3.88 & 8.14 & 1.28 & 10.11 & 3.41 & 4.12 & 7.68 & 1.37 & 10.71 & 3.66 & 2.05 & 2.38 & 0.75 & 6.71 & 2.00 \\
PLU & 1.35 & 3.92 & 2.16 & 5.58 & 1.03 & 1.21 & 3.12 & 1.96 & 5.19 & 0.93 & 1.46 & 4.36 & 2.09 & 5.58 & 1.00 & 1.37 & 3.61 & 1.92 & 5.11 & 0.91 & 1.10 & 2.50 & 2.34 & 5.12 & 1.12 \\
PRE & 1.39 & 5.54 & 1.09 & 4.46 & 0.79 & 1.13 & 4.77 & 1.03 & 4.13 & 0.75 & 1.27 & 6.19 & 0.99 & 4.31 & 0.72 & 1.69 & 8.20 & 1.41 & 5.55 & 1.03 & 0.84 & 4.24 & 0.94 & 4.08 & 0.68 \\
RED & 1.91 & 4.69 & 3.32 & 8.12 & 3.33 & 1.54 & 3.99 & 2.96 & 7.88 & 2.97 & 2.15 & 4.77 & 2.72 & 7.88 & 2.72 & 2.24 & 5.15 & 3.01 & 8.11 & 3.02 & 1.24 & 3.31 & 2.88 & 7.40 & 2.89 \\
SIL & 0.33 & 2.31 & 0.31 & 1.02 & 0.11 & 0.28 & 2.07 & 0.24 & 0.91 & 0.09 & 0.65 & 13.87 & 0.81 & 2.01 & 0.30 & 0.49 & 9.12 & 0.38 & 1.38 & 0.14 & 0.25 & 2.50 & 0.21 & 1.14 & 0.08 \\
SOU & 0.55 & 4.03 & 1.10 & 1.93 & 0.21 & 0.43 & 2.96 & 0.94 & 1.75 & 0.18 & 0.65 & 6.45 & 1.10 & 2.20 & 0.21 & 0.75 & 7.16 & 1.31 & 2.33 & 0.25 & 0.54 & 3.41 & 1.10 & 2.24 & 0.21 \\
SS2 & 0.70 & 2.35 & 0.77 & 2.92 & 0.67 & 0.60 & 2.06 & 0.64 & 3.11 & 0.56 & 1.08 & 7.21 & 1.51 & 4.75 & 1.32 & 1.26 & 6.50 & 1.71 & 6.10 & 1.50 & 0.52 & 1.76 & 0.67 & 2.50 & 0.59 \\
ELE & 0.57 & 3.52 & 1.17 & 1.86 & 0.32 & 0.51 & 2.66 & 1.05 & 1.61 & 0.29 & 1.06 & 10.63 & 1.55 & 2.74 & 0.43 & 1.43 & 20.56 & 3.07 & 4.04 & 0.85 & 0.56 & 2.87 & 1.03 & 1.88 & 0.29 \\
TUB & 0.30 & 2.14 & 0.60 & 1.84 & 0.15 & 0.25 & 1.72 & 0.53 & 1.89 & 0.13 & 0.55 & 7.79 & 0.82 & 2.47 & 0.21 & 0.54 & 4.97 & 0.87 & 2.37 & 0.22 & 0.22 & 1.64 & 0.58 & 1.78 & 0.15 \\
WES & 2.43 & 4.64 & 2.20 & 9.18 & 3.30 & 1.87 & 3.36 & 1.78 & 7.89 & 2.68 & 2.16 & 4.31 & 1.91 & 8.35 & 2.88 & 2.12 & 4.14 & 1.84 & 8.35 & 2.77 & 1.30 & 2.47 & 1.95 & 8.16 & 2.94 \\
ZEN & 1.15 & 3.12 & 0.94 & 5.82 & 1.45 & 0.82 & 2.52 & 0.84 & 4.91 & 1.29 & 1.31 & 5.01 & 1.03 & 6.23 & 1.59 & 1.19 & 6.19 & 0.94 & 5.56 & 1.44 & 0.77 & 1.83 & 0.78 & 4.62 & 1.20 \\
\bottomrule
\end{tabular}
\end{sidewaystable*}

\clearpage
\begin{sidewaystable*}[p]
\centering
\tiny
\setlength{\tabcolsep}{3pt}
\renewcommand{\arraystretch}{1.0}
\caption{Test metrics for models trained on individual pedals using \textbf{t-FiLM} conditioning. Lower is better ($\downarrow$). F: MR-STFT x$10^{-1}$; S: spectral convergence x$10^{-2}$; E: ESR x$10^{-2}$; A: MAE x$10^{-3}$; M: MSE x$10^{-4}$.}
\label{results_tfilm}
\begin{tabular}{l*{25}{r}}
\toprule
& \multicolumn{5}{c}{TCN} & \multicolumn{5}{c}{GCN} & \multicolumn{5}{c}{LSTM} & \multicolumn{5}{c}{GRU} & \multicolumn{5}{c}{S4D} \\
\cmidrule(lr){2-6}\cmidrule(lr){7-11}\cmidrule(lr){12-16}\cmidrule(lr){17-21}\cmidrule(lr){22-26}
Pedal & F & S & E & A & M & F & S & E & A & M & F & S & E & A & M & F & S & E & A & M & F & S & E & A & M \\
\midrule
385 & 3.01 & 6.35 & 1.21 & 6.80 & 1.41 & 2.56 & 5.37 & 0.90 & 5.80 & 1.05 & 4.13 & 9.22 & 2.20 & 9.88 & 2.56 & 4.11 & 9.08 & 2.33 & 10.23 & 2.71 & 3.21 & 7.33 & 1.62 & 8.58 & 1.88 \\
ACQ & 1.31 & 4.19 & 1.26 & 5.22 & 0.88 & 0.95 & 3.31 & 0.98 & 4.08 & 0.69 & 1.49 & 6.42 & 1.96 & 6.25 & 1.37 & 2.41 & 8.84 & 3.45 & 7.93 & 2.42 & 0.88 & 3.04 & 1.11 & 4.09 & 0.78 \\
FEL & 0.70 & 4.30 & 0.86 & 1.95 & 0.18 & 0.60 & 3.57 & 0.69 & 1.82 & 0.14 & 0.62 & 4.19 & 0.77 & 1.97 & 0.16 & 0.71 & 4.84 & 0.92 & 2.28 & 0.19 & 0.56 & 3.48 & 0.71 & 1.85 & 0.15 \\
RUM & 3.08 & 4.58 & 1.04 & 8.49 & 2.06 & 2.35 & 3.67 & 0.94 & 7.99 & 1.87 & 2.24 & 3.92 & 1.62 & 11.01 & 3.23 & 2.05 & 3.35 & 1.59 & 10.75 & 3.16 & 1.40 & 2.03 & 1.20 & 8.77 & 2.38 \\
BLU & 1.15 & 3.44 & 1.32 & 3.86 & 0.93 & 1.01 & 3.13 & 1.15 & 3.65 & 0.81 & 7.29 & 25.84 & 45.71 & 34.71 & 31.99 & 1.68 & 5.30 & 2.12 & 5.21 & 1.48 & 1.08 & 3.09 & 1.39 & 4.05 & 0.97 \\
CHI & 0.62 & 4.47 & 2.38 & 3.70 & 0.88 & 0.52 & 3.83 & 2.20 & 3.34 & 0.82 & 1.80 & 14.66 & 13.27 & 13.54 & 4.92 & 1.98 & 10.46 & 6.54 & 9.06 & 2.42 & 0.70 & 4.66 & 2.33 & 3.66 & 0.86 \\
DUM & 0.68 & 2.67 & 0.36 & 2.04 & 0.18 & 0.52 & 2.04 & 0.23 & 1.58 & 0.11 & 0.64 & 3.90 & 0.43 & 2.55 & 0.21 & 0.57 & 3.15 & 0.36 & 2.19 & 0.18 & 0.60 & 2.41 & 0.35 & 2.20 & 0.17 \\
GLA & 0.35 & 1.66 & 0.22 & 1.58 & 0.12 & 0.28 & 1.43 & 0.24 & 1.76 & 0.13 & 1.49 & 7.04 & 1.65 & 4.66 & 0.89 & 3.38 & 14.92 & 17.70 & 25.85 & 9.50 & 0.28 & 1.35 & 0.26 & 1.77 & 0.14 \\
HON & 0.44 & 3.62 & 1.07 & 2.26 & 0.39 & 0.42 & 3.57 & 1.02 & 2.19 & 0.38 & 2.89 & 23.65 & 14.55 & 12.33 & 5.36 & 1.29 & 10.81 & 5.90 & 8.18 & 2.17 & 0.40 & 3.77 & 1.04 & 2.36 & 0.38 \\
JAN & 0.48 & 2.21 & 0.39 & 2.25 & 0.18 & 0.40 & 2.00 & 0.46 & 2.51 & 0.22 & 1.80 & 13.09 & 4.02 & 9.09 & 1.87 & 2.16 & 10.99 & 6.80 & 11.46 & 3.16 & 0.42 & 1.92 & 0.37 & 2.12 & 0.17 \\
KOT & 0.20 & 1.86 & 0.31 & 0.68 & 0.05 & 0.14 & 1.20 & 0.13 & 0.46 & 0.02 & 0.56 & 9.33 & 9.60 & 7.08 & 1.59 & 0.59 & 4.06 & 1.40 & 1.16 & 0.23 & 0.17 & 1.45 & 0.20 & 0.61 & 0.03 \\
KTR & 0.32 & 2.20 & 0.29 & 1.16 & 0.07 & 0.29 & 1.96 & 0.26 & 1.15 & 0.06 & 0.42 & 4.72 & 0.50 & 1.74 & 0.12 & 0.48 & 5.24 & 0.47 & 1.75 & 0.11 & 0.24 & 1.87 & 0.29 & 1.24 & 0.07 \\
LIG & 0.58 & 2.54 & 0.30 & 1.41 & 0.11 & 0.52 & 2.59 & 0.30 & 1.31 & 0.11 & 1.85 & 8.84 & 4.16 & 3.94 & 1.60 & 0.68 & 4.50 & 0.50 & 2.01 & 0.19 & 0.27 & 1.50 & 0.15 & 1.17 & 0.06 \\
MOF & 1.97 & 4.79 & 3.21 & 8.05 & 3.08 & 1.95 & 4.32 & 3.24 & 7.76 & 3.11 & 1.87 & 4.05 & 4.11 & 8.79 & 3.95 & 2.71 & 5.02 & 5.67 & 10.24 & 5.45 & 1.26 & 2.70 & 3.64 & 8.04 & 3.50 \\
OCD & 0.98 & 3.02 & 0.57 & 4.15 & 0.56 & 0.74 & 2.39 & 0.56 & 4.33 & 0.54 & 1.15 & 4.66 & 0.86 & 5.41 & 0.84 & 0.97 & 3.32 & 0.64 & 4.64 & 0.63 & 0.99 & 3.08 & 0.49 & 3.90 & 0.48 \\
BEE & 2.25 & 3.75 & 0.53 & 6.12 & 1.15 & 1.78 & 2.61 & 0.39 & 5.39 & 0.86 & 1.69 & 4.56 & 1.16 & 10.18 & 2.54 & 1.47 & 3.21 & 0.79 & 7.92 & 1.73 & 0.97 & 1.45 & 0.37 & 4.75 & 0.81 \\
ZOI & 3.24 & 3.44 & 0.82 & 7.03 & 2.20 & 2.54 & 2.71 & 0.69 & 6.59 & 1.84 & 3.91 & 6.64 & 1.54 & 10.65 & 4.11 & 3.29 & 4.82 & 0.96 & 8.17 & 2.58 & 2.47 & 2.67 & 0.59 & 6.56 & 1.57 \\
PLU & 1.28 & 3.29 & 1.58 & 4.47 & 0.76 & 1.14 & 2.88 & 1.60 & 4.28 & 0.76 & 1.28 & 3.49 & 2.42 & 5.89 & 1.15 & 1.17 & 3.07 & 2.02 & 5.13 & 0.96 & 1.41 & 3.25 & 2.28 & 5.39 & 1.08 \\
PRE & 1.26 & 4.75 & 0.76 & 3.56 & 0.56 & 1.09 & 4.32 & 0.66 & 3.13 & 0.48 & 1.05 & 5.89 & 1.00 & 4.28 & 0.73 & 1.08 & 5.24 & 0.95 & 4.12 & 0.69 & 0.94 & 3.89 & 0.77 & 3.50 & 0.56 \\
RED & 1.75 & 3.97 & 2.26 & 6.69 & 2.27 & 1.47 & 3.59 & 2.31 & 6.39 & 2.32 & 1.90 & 4.48 & 3.42 & 8.63 & 3.43 & 1.89 & 4.34 & 3.03 & 8.23 & 3.04 & 1.27 & 3.06 & 2.34 & 6.89 & 2.35 \\
SIL & 0.34 & 2.12 & 0.26 & 1.04 & 0.09 & 0.27 & 1.87 & 0.19 & 0.89 & 0.07 & 0.34 & 5.69 & 0.34 & 1.32 & 0.12 & 0.48 & 6.32 & 0.45 & 1.34 & 0.16 & 0.25 & 2.01 & 0.16 & 0.90 & 0.06 \\
SOU & 0.53 & 4.10 & 0.86 & 1.70 & 0.16 & 0.43 & 2.84 & 0.75 & 1.47 & 0.14 & 0.39 & 3.95 & 0.96 & 1.80 & 0.18 & 0.43 & 3.68 & 1.17 & 2.11 & 0.22 & 0.34 & 1.90 & 0.66 & 1.36 & 0.13 \\
SS2 & 0.75 & 2.54 & 0.55 & 2.77 & 0.48 & 0.69 & 2.25 & 0.50 & 2.40 & 0.44 & 0.82 & 4.64 & 1.52 & 5.27 & 1.33 & 0.65 & 3.10 & 1.20 & 3.14 & 1.05 & 0.50 & 1.58 & 0.65 & 2.44 & 0.57 \\
ELE & 0.58 & 3.00 & 0.80 & 1.52 & 0.22 & 0.54 & 3.16 & 0.76 & 1.41 & 0.21 & 1.66 & 10.95 & 3.07 & 3.59 & 0.85 & 3.37 & 19.16 & 6.17 & 5.21 & 1.71 & 0.57 & 3.01 & 0.91 & 2.14 & 0.25 \\
TUB & 0.28 & 1.82 & 0.42 & 1.43 & 0.11 & 0.24 & 1.45 & 0.35 & 1.30 & 0.09 & 0.35 & 3.31 & 0.70 & 2.11 & 0.17 & 0.63 & 3.19 & 0.75 & 2.12 & 0.19 & 0.25 & 1.53 & 0.33 & 1.33 & 0.08 \\
WES & 2.07 & 3.81 & 1.48 & 7.15 & 2.22 & 1.63 & 2.87 & 1.38 & 6.77 & 2.08 & 1.79 & 3.53 & 1.82 & 8.04 & 2.74 & 1.78 & 3.41 & 1.98 & 8.57 & 2.98 & 1.20 & 2.14 & 1.47 & 7.07 & 2.21 \\
ZEN & 1.20 & 2.65 & 0.68 & 4.36 & 1.05 & 0.95 & 2.30 & 0.62 & 4.06 & 0.95 & 1.12 & 5.51 & 0.98 & 6.09 & 1.51 & 0.92 & 3.44 & 0.88 & 5.25 & 1.35 & 1.24 & 2.40 & 0.61 & 4.44 & 0.93 \\
\bottomrule
\end{tabular}
\end{sidewaystable*}

\clearpage
\begin{sidewaystable*}[p]
\centering
\tiny
\setlength{\tabcolsep}{3pt}
\renewcommand{\arraystretch}{1.0}
\caption{Test metrics for models trained on individual pedals using \textbf{z-FiLM} conditioning. Lower is better ($\downarrow$). F: MR-STFT x$10^{-1}$; S: spectral convergence x$10^{-2}$; E: ESR x$10^{-2}$; A: MAE x$10^{-3}$; M: MSE x$10^{-4}$.}
\label{results_zfilm}
\begin{tabular}{l*{25}{r}}
\toprule
& \multicolumn{5}{c}{TCN} & \multicolumn{5}{c}{GCN} & \multicolumn{5}{c}{LSTM} & \multicolumn{5}{c}{GRU} & \multicolumn{5}{c}{S4D} \\
\cmidrule(lr){2-6}\cmidrule(lr){7-11}\cmidrule(lr){12-16}\cmidrule(lr){17-21}\cmidrule(lr){22-26}
Pedal & F & S & E & A & M & F & S & E & A & M & F & S & E & A & M & F & S & E & A & M & F & S & E & A & M \\
\midrule
385 & 3.79 & 8.04 & 2.03 & 9.69 & 2.37 & 2.89 & 6.18 & 1.21 & 6.69 & 1.41 & 4.72 & 10.29 & 2.74 & 11.45 & 3.20 & 4.73 & 10.34 & 2.73 & 11.49 & 3.18 & 2.63 & 5.92 & 1.07 & 6.47 & 1.25 \\
ACQ & 1.16 & 4.09 & 1.49 & 4.84 & 1.05 & 0.89 & 3.02 & 1.15 & 4.15 & 0.81 & 1.16 & 4.62 & 1.28 & 5.22 & 0.90 & 1.24 & 4.71 & 1.45 & 5.11 & 1.02 & 0.89 & 3.07 & 1.26 & 4.55 & 0.88 \\
FEL & 0.73 & 4.70 & 1.08 & 2.25 & 0.22 & 0.62 & 3.76 & 0.89 & 2.12 & 0.18 & 0.64 & 4.10 & 0.78 & 1.98 & 0.16 & 0.68 & 4.78 & 0.92 & 2.30 & 0.19 & 0.53 & 3.21 & 0.98 & 2.17 & 0.20 \\
RUM & 3.43 & 5.76 & 1.45 & 10.59 & 2.89 & 2.57 & 4.14 & 1.24 & 9.64 & 2.47 & 2.01 & 3.96 & 1.78 & 11.63 & 3.55 & 2.31 & 3.83 & 1.78 & 11.65 & 3.54 & 1.41 & 2.02 & 1.28 & 9.08 & 2.55 \\
BLU & 1.12 & 3.41 & 1.86 & 4.35 & 1.30 & 0.92 & 2.96 & 1.53 & 4.04 & 1.07 & 1.42 & 6.80 & 1.73 & 4.71 & 1.21 & 1.49 & 5.96 & 1.52 & 4.33 & 1.07 & 0.70 & 2.31 & 1.59 & 4.12 & 1.11 \\
CHI & 0.61 & 4.11 & 3.88 & 4.26 & 1.44 & 0.53 & 4.00 & 2.46 & 3.76 & 0.91 & 0.71 & 5.33 & 2.77 & 4.28 & 1.03 & 1.02 & 6.05 & 4.09 & 4.52 & 1.66 & 0.53 & 3.28 & 4.09 & 4.22 & 1.51 \\
DUM & 0.70 & 2.84 & 0.50 & 2.55 & 0.25 & 0.50 & 1.97 & 0.33 & 2.23 & 0.17 & 0.50 & 3.18 & 0.34 & 2.31 & 0.17 & 0.52 & 3.23 & 0.34 & 2.54 & 0.17 & 0.45 & 1.82 & 0.34 & 2.10 & 0.17 \\
GLA & 0.44 & 4.04 & 0.38 & 2.06 & 0.20 & 0.36 & 3.43 & 0.32 & 1.93 & 0.17 & 0.42 & 4.07 & 0.38 & 2.40 & 0.20 & 0.44 & 3.87 & 0.63 & 3.06 & 0.34 & 0.31 & 3.26 & 0.32 & 1.97 & 0.16 \\
HON & 0.48 & 4.36 & 1.51 & 2.59 & 0.56 & 0.43 & 4.17 & 1.42 & 2.47 & 0.52 & 0.75 & 7.47 & 3.25 & 4.04 & 1.20 & 0.55 & 5.11 & 1.31 & 2.82 & 0.54 & 0.40 & 3.80 & 1.42 & 2.68 & 0.48 \\
JAN & 0.56 & 5.25 & 0.49 & 2.22 & 0.23 & 0.50 & 4.94 & 0.45 & 2.18 & 0.21 & 0.70 & 6.18 & 0.63 & 2.69 & 0.29 & 0.61 & 5.22 & 0.61 & 2.95 & 0.28 & 0.49 & 4.93 & 0.55 & 2.75 & 0.25 \\
KOT & 0.18 & 1.59 & 0.24 & 0.61 & 0.04 & 0.14 & 1.24 & 0.17 & 0.55 & 0.03 & 0.77 & 6.83 & 3.85 & 2.13 & 0.64 & 0.34 & 2.73 & 0.64 & 1.63 & 0.11 & 0.14 & 1.17 & 0.18 & 0.55 & 0.03 \\
KTR & 0.30 & 2.13 & 0.36 & 1.39 & 0.08 & 0.27 & 1.84 & 0.32 & 1.28 & 0.07 & 0.35 & 3.96 & 0.35 & 1.69 & 0.08 & 0.31 & 3.09 & 0.32 & 1.42 & 0.07 & 0.20 & 1.59 & 0.28 & 1.14 & 0.06 \\
LIG & 0.54 & 2.74 & 0.34 & 1.39 & 0.13 & 0.48 & 2.25 & 0.22 & 1.23 & 0.09 & 0.60 & 4.26 & 0.73 & 2.27 & 0.28 & 0.54 & 3.38 & 0.26 & 1.46 & 0.10 & 0.26 & 1.67 & 0.18 & 1.20 & 0.07 \\
MOF & 2.16 & 5.50 & 5.34 & 10.47 & 5.13 & 2.09 & 5.04 & 4.39 & 9.38 & 4.22 & 3.04 & 6.98 & 4.58 & 10.49 & 4.41 & 3.06 & 6.93 & 4.71 & 10.35 & 4.53 & 1.66 & 3.30 & 5.08 & 9.18 & 4.88 \\
OCD & 0.97 & 3.19 & 0.63 & 4.39 & 0.62 & 0.78 & 2.62 & 0.53 & 3.84 & 0.52 & 1.07 & 4.92 & 0.76 & 5.11 & 0.75 & 1.02 & 4.40 & 0.65 & 4.75 & 0.64 & 0.68 & 2.38 & 0.59 & 4.02 & 0.58 \\
BEE & 2.64 & 4.33 & 0.82 & 8.49 & 1.78 & 1.92 & 2.99 & 0.58 & 7.11 & 1.28 & 2.96 & 6.90 & 1.75 & 12.05 & 3.81 & 2.29 & 4.83 & 1.46 & 9.53 & 2.22 & 5.13 & 8.26 & 1.45 & 13.87 & 4.46 \\
ZOI & 3.13 & 3.55 & 0.84 & 8.44 & 2.99 & 2.54 & 2.82 & 0.69 & 7.36 & 2.28 & 3.06 & 4.47 & 1.20 & 9.25 & 3.20 & 3.20 & 4.89 & 1.15 & 9.15 & 3.07 & 1.94 & 2.22 & 1.03 & 6.48 & 1.85 \\
PLU & 1.50 & 4.38 & 2.42 & 5.96 & 1.15 & 1.40 & 3.72 & 2.16 & 5.40 & 1.03 & 2.17 & 5.12 & 2.09 & 5.64 & 0.99 & 2.26 & 5.64 & 2.20 & 5.83 & 1.05 & 1.30 & 2.97 & 2.44 & 5.42 & 1.16 \\
PRE & 1.41 & 5.50 & 1.07 & 4.37 & 0.78 & 1.09 & 4.65 & 0.88 & 3.88 & 0.64 & 0.92 & 4.61 & 0.95 & 3.89 & 0.69 & 1.00 & 4.85 & 0.95 & 4.04 & 0.69 & 0.85 & 4.16 & 0.99 & 3.90 & 0.72 \\
RED & 1.91 & 4.75 & 3.47 & 8.37 & 3.48 & 1.61 & 4.06 & 2.86 & 7.54 & 2.86 & 1.79 & 4.23 & 2.82 & 8.14 & 2.83 & 2.09 & 4.54 & 2.75 & 7.97 & 2.75 & 1.32 & 3.48 & 3.05 & 7.70 & 3.06 \\
SIL & 0.75 & 16.13 & 0.43 & 1.47 & 0.16 & 0.66 & 15.53 & 0.30 & 1.32 & 0.11 & 1.09 & 26.74 & 0.45 & 1.57 & 0.17 & 1.08 & 25.81 & 0.46 & 1.62 & 0.17 & 0.53 & 13.31 & 0.24 & 1.26 & 0.09 \\
SOU & 0.51 & 3.86 & 1.05 & 1.84 & 0.20 & 0.41 & 2.74 & 0.92 & 1.78 & 0.18 & 0.43 & 4.08 & 1.05 & 1.96 & 0.20 & 0.40 & 4.20 & 1.17 & 2.00 & 0.21 & 0.42 & 2.66 & 1.41 & 2.51 & 0.22 \\
SS2 & 0.69 & 2.30 & 0.74 & 3.08 & 0.64 & 0.56 & 1.84 & 0.61 & 2.54 & 0.54 & 0.60 & 2.66 & 0.90 & 3.08 & 0.78 & 0.58 & 2.44 & 0.60 & 3.04 & 1.04 & 0.42 & 1.53 & 0.61 & 2.26 & 0.53 \\
ELE & 0.57 & 3.57 & 1.18 & 1.68 & 0.33 & 0.54 & 3.62 & 1.13 & 1.72 & 0.31 & 0.95 & 8.35 & 1.45 & 2.32 & 0.40 & 1.05 & 7.61 & 1.41 & 2.20 & 0.39 & 0.49 & 3.17 & 0.98 & 1.46 & 0.27 \\
TUB & 0.29 & 2.06 & 0.57 & 1.77 & 0.14 & 0.25 & 1.67 & 0.50 & 1.71 & 0.12 & 0.30 & 2.33 & 0.63 & 2.02 & 0.16 & 0.31 & 2.61 & 0.57 & 2.01 & 0.14 & 0.23 & 1.74 & 0.50 & 1.83 & 0.14 \\
WES & 2.05 & 3.97 & 2.07 & 8.72 & 3.12 & 1.80 & 3.33 & 1.93 & 8.30 & 2.91 & 1.82 & 3.60 & 1.92 & 8.23 & 2.89 & 2.34 & 4.07 & 2.11 & 9.36 & 3.17 & 1.97 & 3.75 & 2.89 & 13.49 & 4.35 \\
ZEN & 1.19 & 4.01 & 0.93 & 5.27 & 1.43 & 0.91 & 3.69 & 0.86 & 4.92 & 1.33 & 1.05 & 4.69 & 1.00 & 5.50 & 1.54 & 1.08 & 4.88 & 0.89 & 5.21 & 1.36 & 0.85 & 3.25 & 0.82 & 4.81 & 1.26 \\
\bottomrule
\end{tabular}
\end{sidewaystable*}

\end{appendices}

\backmatter

\clearpage

\bibliography{bibliography}

\end{document}